\pdfoutput=1
\documentclass[10pt]{preprint}
\usepackage{mathtools}
\usepackage{makecell}
\usepackage{multirow}
\usepackage{pifont}
\usepackage{silence}
\usepackage[normalem]{ulem}
\usepackage{etoolbox}
\NewCommandCopy{\origemph}{\emph}
\NewCommandCopy{\origtextit}{\textit}
\DeclareRobustCommand{\emph}[1]{{\itshape\uline{#1}}}
\DeclareRobustCommand{\textit}[1]{{\itshape\uline{#1}}}
\AtBeginEnvironment{tabular}{\RenewCommandCopy{\emph}{\origemph}\RenewCommandCopy{\textit}{\origtextit}}
\usepackage{tabularx}
\AtBeginEnvironment{tabular*}{\RenewCommandCopy{\emph}{\origemph}\RenewCommandCopy{\textit}{\origtextit}}
\AtBeginEnvironment{tabularx}{\RenewCommandCopy{\emph}{\origemph}\RenewCommandCopy{\textit}{\origtextit}}
\newcommand{\pz}{\phantom{0}}
\usepackage{placeins}
\usepackage{subcaption}
\usepackage{xspace}
\usepackage{xurl}
\usepackage{xr-hyper}
\usepackage[capitalize]{cleveref}
\newcommand{\R}{\mathbb{R}}

\newcommand{\oursrow}{\rowcolor{ourrow}}

\definecolor{nostosaccent}{HTML}{A86A00}

\newcommand{\methodname}{Nostos}

\newcommand{\methodicon}{\raisebox{-0.20\height}{\includegraphics[height=1.34em]{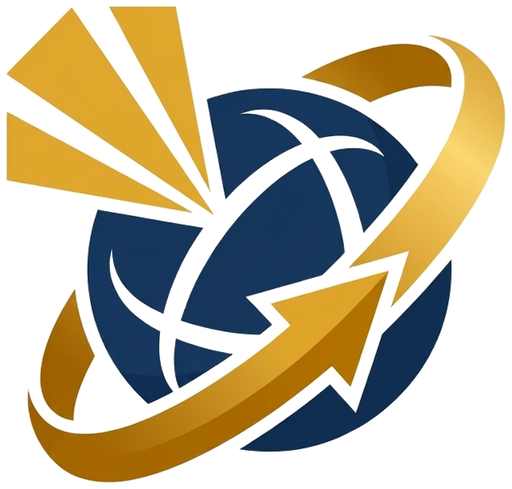}}}

\headerlabel{}
\headerdate{November 2026}
\title{\methodicon\hspace{0.26em}\textcolor{nostosaccent}{\methodname{}}: Towards Place Permanence\\in Interactive World Generation}
\shorttitle{\methodname{}: Towards Place Permanence in Interactive World Generation}
\newcommand{\githubowner}{BinCVER}
\newcommand{\hfowner}{laputazz}
\newcommand{\releaserepo}{nostos}
\usepackage{simpleicons}
\newcommand{\releaselink}[3]{\href{https://#2}{\textcolor{accentcolor}{#1}\hspace{0.4em}\textcolor{linkamber}{#3}}}
\author{Guoxi Huang}
\affiliation{School of Computer Science and Digital Technologies, Aston University, Birmingham, B4 7ET, United Kingdom}
\email{g.huang2@aston.ac.uk}
\links{\releaselink{\faIcon{globe}}{bincver.github.io/\releaserepo}{Project Page}\hspace{1.8em}%
  \releaselink{\simpleicon{huggingface}}{huggingface.co/\hfowner/\releaserepo}{Model Weights}\hspace{1.8em}%
  \releaselink{\faIcon{github}}{github.com/\githubowner/\releaserepo}{Code}}

\newcommand{\mem}{\mathcal M}
\newcommand{\kv}{\mathcal K}

\teaser{%
  \centering
  \includegraphics[width=\textwidth]{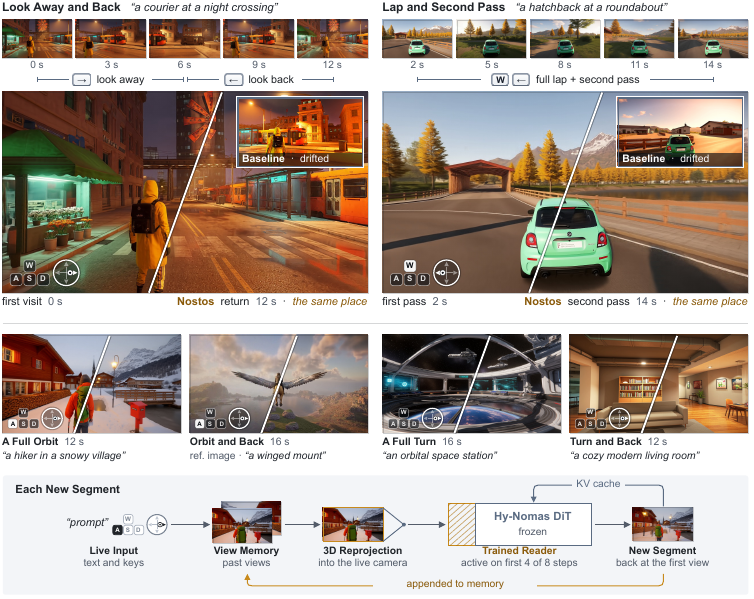}
  \par\vspace{4pt}%
  \captionof{figure}{\textbf{\textcolor{nostosaccent}{\methodname{}} turns live video streams into persistent,
  revisitable worlds.} For interactive video generation to feel like a playable virtual world, places must endure out of
  sight: when a player looks away, orbits a character, or drives a lap and returns, the surroundings should remain
  intact while actors and vehicles keep moving. Existing streaming generators instead drift into an unfamiliar scene upon
  return, even with a complete lifelong KV cache (Baseline insets: native Hy-Nomas). \methodname{} runs online from
  text or a reference image under live key controls without future lookahead, maintaining place permanence across
  third-person gameplay and first-person exploration: each split tile pairs the first visit (upper left) with the
  returned view (lower right) around live moving subjects (Fig.~\ref{fig:method}). The game-style overlay at the lower
  left shows the keys held at the start (W/A/S/D move, the dial turns the camera).}
  \label{fig:teaser}
}

\begin{abstract}
When a user explores an interactive video world and returns to an earlier viewpoint, the surrounding scene should still
be there even as characters and vehicles move on. Current streaming world models lack this \kwconcept{place
permanence}: even with a full lifelong key--value (KV) cache, past tokens remain in their original camera views, so the
scene drifts upon return. We present \kwmethod{\methodname{}}, a view-aligned projective memory for streaming video
diffusion transformers (DiTs) that adds only $0.115\%$ trainable parameters without modifying the backbone or its KV
cache. At each segment, \methodname{} retrieves recent and long-lag past views by 3D frustum overlap, warps them into
the live camera in pixel space, and re-encodes them with causal reliability cues. Simply injecting warped views would
drag moving subjects back to past poses. Instead, a reader trained on causal past prefixes uses a static-surface prior
and Null-slotted cross-attention to reuse static structure and keep foreground actors coherent and moving. Conditioning
only the high-noise denoising steps anchors coarse 3D layout, while unconditioned low-noise steps avoid blurring fine
texture under monocular warp errors. \methodname{} raises revisit background PSNR over native Hy-Nomas from $10.78$ to
$16.46$\,dB on third-person game loops and $8.55$ to $14.46$\,dB in CARLA, and lifts held-out first-person endpoint PSNR
from $9.72$ to $13.67$\,dB. Across these benchmarks, it also outperforms Matrix-Game~3.5, Memorizon, and SANA-WM in
revisit fidelity, even when they receive the initial frame on text-only prompts, and generalizes to
single-image-initialized worlds.
\end{abstract}

\begin{document}
\maketitle

\section{Introduction}
\label{sec:intro}
Interactive world models turn live keyboard, camera, and text commands into a continuous video stream, generating one
segment at a time without future lookahead so a player or agent can inhabit an environment created on the fly
\citep{genie,gamengen,worldplay,hynomasreport}. To function as a playable virtual game engine, such a stream requires
\kwconcept{place permanence}. Just as object permanence keeps an object in existence when out of sight, a location left
behind must remain intact when the camera returns, even as characters and vehicles keep moving within it.

Yet as shown in Fig.~\ref{fig:teaser}, current streaming generators routinely lose a place once it leaves the screen,
even when no history is evicted. Hy-Nomas~\citep{hynomasreport,hynomas2026} retains its full lifelong key--value (KV)
cache, yet turning away from a character and looking back lands on a different street, and completing a roundabout lap
enters an unfamiliar road. Without place permanence, a player who checks a side street finds the building behind them
gone, and a vehicle or embodied agent cannot reliably return to a starting straight, doorway, or landmark seen seconds
earlier.

Existing streaming memory designs do not fix this failure
\citep{worldmem,cam,worldkv,memorizon,matrixgame35,sanawm,worldt3}. Attention-side approaches, from full or compressed
KV caches to pose-matched frame retrieval and linear fast-weight states, keep stored tokens in the camera rays and 2D
grid coordinates of the segments where they were generated (Fig.~\ref{fig:hy-memory-comparison}). Under 3D parallax or
wide-angle turns, visually contiguous recent frames dominate causal self-attention while distant first-visit tokens
enter without pixel-to-pixel correspondence to the live view (\kwlimit{unaligned soft conditioning}). Larger caches or
extra retrieved views cannot bridge this coordinate mismatch: on third-person loops, the generator still redraws a
drifted background or drops and deforms the foreground subject (Figs.~\ref{fig:qual_tp_worlds}
and~\ref{fig:qual_tp_carla}). Explicit 3D scene reconstructions avoid background drift, but bake moving characters and
vehicles into their first-visit poses.

We present \kwmethod{\methodname{}}, a view-aligned projective memory that adds place permanence to a
\kwconcept{streaming video DiT} without modifying its pretrained weights or lifelong KV cache (Fig.~\ref{fig:method}).
Because a text-generated stream has no persistent 3D mesh and unaligned cache tokens cannot establish cross-view
correspondence under parallax, \methodname{} retrieves complementary short-horizon and long-lag past views by 3D
frustum overlap and projects them causally into the live camera in pixel space alongside geometric reliability cues
(Sec.~\ref{sec:memory}). Warping a past third-person view, however, also drags foreground avatars and vehicles back to
their outdated poses. To reuse static geometry without ghosting live actors, a multi-layer cross-attention reader pairs
a learned static-surface prior with a zero-residual \texttt{Null} sink, trained on leak-free causal prefixes with
region-balanced supervision and two-stage solver calibration (Secs.~\ref{sec:unified_reader} and~\ref{sec:training}).
Moreover, under a squared flow objective, small depth or pose errors average competing spatial hypotheses, anchoring
global layout at high noise yet blurring fine texture at low noise. Conditioning only high-noise layout steps anchors
scene structure while leaving the unconditioned DiT to generate sharp low-noise detail under regional color
preservation (Sec.~\ref{sec:training}).

\methodname{} introduces only $0.115\%$ trainable parameters on a frozen generator and supports both image-referenced
and text-started worlds (Secs.~\ref{sec:third_person}--\ref{sec:first_person}). On third-person game worlds across
orbiting, look-away, and multi-pass trajectories, it raises revisit background PSNR over Hy-Nomas from $10.78$ to
$16.46$\,dB, lowers LPIPS from $0.607$ to $0.374$, and retains $0.90$ of first-visit sharpness. Against rendered ground
truth in CARLA \texttt{Town07}, background PSNR rises from $8.55$ to $14.46$\,dB, and on held-out first-person
exploration, endpoint PSNR improves from $9.72$ to $13.67$\,dB. Even when Matrix-Game~3.5~\citep{matrixgame35},
Memorizon~\citep{memorizon}, and SANA-WM~\citep{sanawm} condition directly on the shared initial frame while
\methodname{} starts from text alone, \methodname{} outperforms all three in revisit fidelity and subject consistency
across both camera perspectives.

Our contributions are summarized as follows:
\begin{itemize}
\item \kwconcept{View-aligned selective memory}: We design a dual-horizon 3D projective memory and Null-slotted
cross-attention reader for a frozen streaming video DiT, restoring revisited static scenes while keeping foreground
subjects coherent and moving.
\item \kwconcept{Causal prefix learning and coarse-to-fine conditioning}: We train the reader on leak-free causal
prefixes with region-balanced supervision and distillation-free solver calibration, and restrict memory conditioning to
high-noise layout steps to preserve low-noise sharpness.
\item \kwconcept{Third-person and first-person revisit evaluation}: We introduce a 21-world third-person game revisit
suite alongside ground-truth CARLA loops, single-image-referenced worlds, and held-out first-person benchmarks,
improving revisit fidelity and subject consistency over Hy-Nomas, Matrix-Game~3.5, Memorizon, and SANA-WM across both
perspectives.
\end{itemize}

\section{Background}
\label{sec:background}

\subsection{Related Work}
\label{sec:related}
\paragraph{Interactive world models.}
Action-conditioned video generators have progressed from domain-specific neural game engines
\citep{genie,gamengen,diamond,mineworld} to open-domain streaming world models driven online by camera or keyboard inputs
\citep{worldplay,worldplay2,yume,matrixgame2,matrixgame3,matrixgame35,gamecraft,sanawm,reworld,infiniteworld}, combining
camera pose conditioning \citep{motionctrl,cameractrl,ac3d,cameractrl2} with causal autoregressive training, history
conditioning, or few-step distillation
\citep{diffusionforcing,dfot,selfforcing,causvid,longlive,selfforcingpp,rollingforcing,ringforcing,historyforcing,commitforcing}.
Hy-Nomas \citep{hynomasreport,hynomas2026} maintains a complete lifelong KV cache under interleaved text and camera
control yet leaves long-horizon spatial consistency open (Sec.~\ref{sec:setting}). Recent benchmarks target revisit
fidelity alongside action control \citep{mind,r2m,worldmembench}, and causal audits test whether video memories
genuinely condition on retrieved content rather than prompt priors \citep{memspecificity,morememory}.

\paragraph{Frame and cache retrieval.}
Most memory mechanisms for streaming video store past frames, patches, or KV blocks and expose them to attention.
Representative methods retrieve reference views by camera pose, timestamp, or frustum overlap
\citep{worldmem,cam,vrag,memoryforcing2025}, compress or recall evicted cache tokens beyond the native context window
\citep{worldkv,framepack,relic,memorizon,matrixgame35}, or select history adaptively through learned queries or
sparse KV retrieval \citep{memlearner,l2r,omnimem}. Related designs extend sequence state with linear attention or state-space layers
\citep{lcssm,sanawm} or inject pose-matched history into the KV cache at inference \citep{closingloop}. Because
retrieved frames and KV entries remain in their source viewpoints without geometric alignment
(Fig.~\ref{fig:hy-memory-comparison}), attention must infer correspondence implicitly and revisits remain prone to drift.

\paragraph{Spatially structured memory.}
Explicit 3D world pipelines lift generated frames into point clouds, surfels, Gaussians, or octrees and render them
into novel views
\citep{gen3c,spatialmem,vmem,spatia,voyager,viewcrafter,wonderworld,persist,worldweave,octworld,gsexplorer,lyra2}, or
synthesize camera trajectories offline \citep{seva}, typically assuming static scenes. Latent spatial memories route or
aggregate tokens using geometric cues \citep{lsm,gear,mosaicmem,anchorweave}, fixed-capacity memories compress history
into fast weights, planes, slots, or recurrent states
\citep{worldt3,honeycomb,loci,smart,tttvideo,titans,ttt}, view-conditioned readers distill it into a fixed token set
\citep{worldcrafter}, and ray-based positional encodings inject camera
geometry into attention \citep{prope,rayrope,ucpe}. Recent dynamic world memories track valid-time or 4D latent states
\citep{oldnotfalse,fourlc}, separate object or deviation-aware representations \citep{hybridmem,totem,robustdreamer}, or
model unobserved state changes \citep{liveworld,statefulvwm}. Rather than building a global static 3D reconstruction or
compressing history into lossy state weights, \methodname{} keeps the streaming DiT and KV cache fixed and fuses
causally projected views through a selective Null-slotted reader.

\subsection{Preliminaries and Problem Formulation}
\label{sec:setting}

\begin{figure}[!ht]
 \centering
 \includegraphics[width=\textwidth]{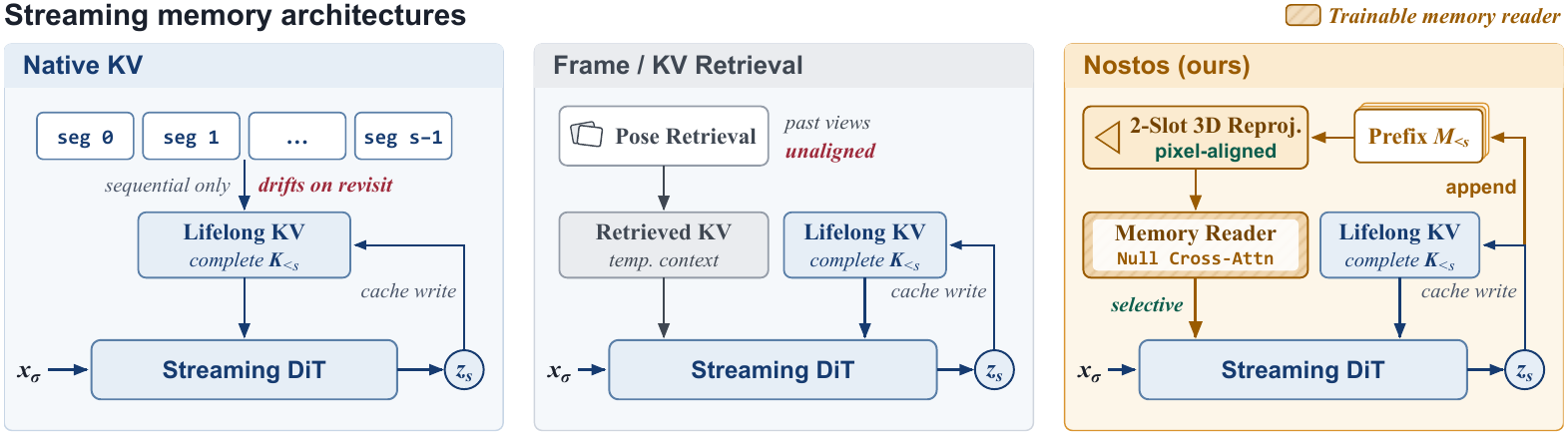}
 \caption{\textbf{Streaming memory paradigms alongside complete native KV.}
 \textcolor{themecolor}{\textbf{Native KV}} attends sequentially to past segments in their generation-time viewpoints
 and drifts upon return. \textcolor{muted}{\textbf{Frame / KV Retrieval}} appends past views as unaligned soft context.
 \textcolor{nostosaccent}{\textbf{\methodname{}}} reprojects complementary past views into the live camera and fuses
 them selectively via a Null-slotted reader without modifying the DiT.}
 \label{fig:hy-memory-comparison}
\end{figure}

\paragraph{Interactive streaming video DiT.}
\methodname{} operates on a pretrained interactive streaming world model, Hy-Nomas \citep{hynomasreport,hynomas2026},
which synthesizes video causally in 48-frame segments ($2$\,s at $24$\,fps). A causal video autoencoder
\citep{dcvideogen} compresses each segment into 12 latent frames on a $22\times 40$ spatial grid ($N=10{,}560$ tokens per segment). At live
segment $s$, online camera commands without future lookahead define per-frame extrinsics $P_s=\{(R_f,o_f)\in\mathrm{SE}(3)\}$
in start-frame coordinates. Under rectified flow \citep{rectflow,flowmatching}, clean segment latents $z_s$ are
interpolated with Gaussian noise $\varepsilon\sim\mathcal N(0,I)$ via $x_\sigma=(1-\sigma)z_s+\sigma\varepsilon$,
defining target velocity $v^*=\varepsilon-z_s$. An Euler solver denoises segment $s$ conditioned on the complete
lifelong KV cache $\kv_{<s}$ of previously generated segments $<s$, text embeddings $c_{\mathrm{txt}}$, and native camera-pose
encodings $\psi_{\mathrm{cam}}(P_s)$:
\begin{equation}
 \hat v_s = v_\theta\!\left(x_\sigma,\,\sigma,\,\kv_{<s},\,c_{\mathrm{txt}},\,\psi_{\mathrm{cam}}(P_s)\right),\qquad
 \hat z_s = x_\sigma - \sigma\hat v_s,\qquad
 x_{\sigma'} = x_\sigma + (\sigma'-\sigma)\hat v_s.
 \label{eq:streaming-dit}
\end{equation}
Once segment $s$ finishes denoising, clean latent $z_s$ is appended to $\kv_{<s+1}$ for subsequent segments. Because
tokens in $\kv_{<s}$ retain their generation-time spatial grid positions and camera encodings without pixel-level
correspondence to $P_s$, causal self-attention after a camera excursion is dominated by recent segments and drifts on
revisits (Fig.~\ref{fig:hy-memory-comparison}).

\paragraph{Problem formulation: scene persistence in streaming generation.}
Given only previously generated segments $<s$ and live query poses $P_s$, long-horizon scene persistence requires three
properties: (i)~restoring previously observed static geometry and appearance upon viewpoint return, (ii)~allowing moving
foreground subjects and newly disoccluded regions to evolve naturally under live commands without ghosting stale poses,
and (iii)~leaving unvisited views and native generation unperturbed.

\section{Method}
\label{sec:method}

\begin{figure}[!t]
 \centering
 \includegraphics[width=\textwidth]{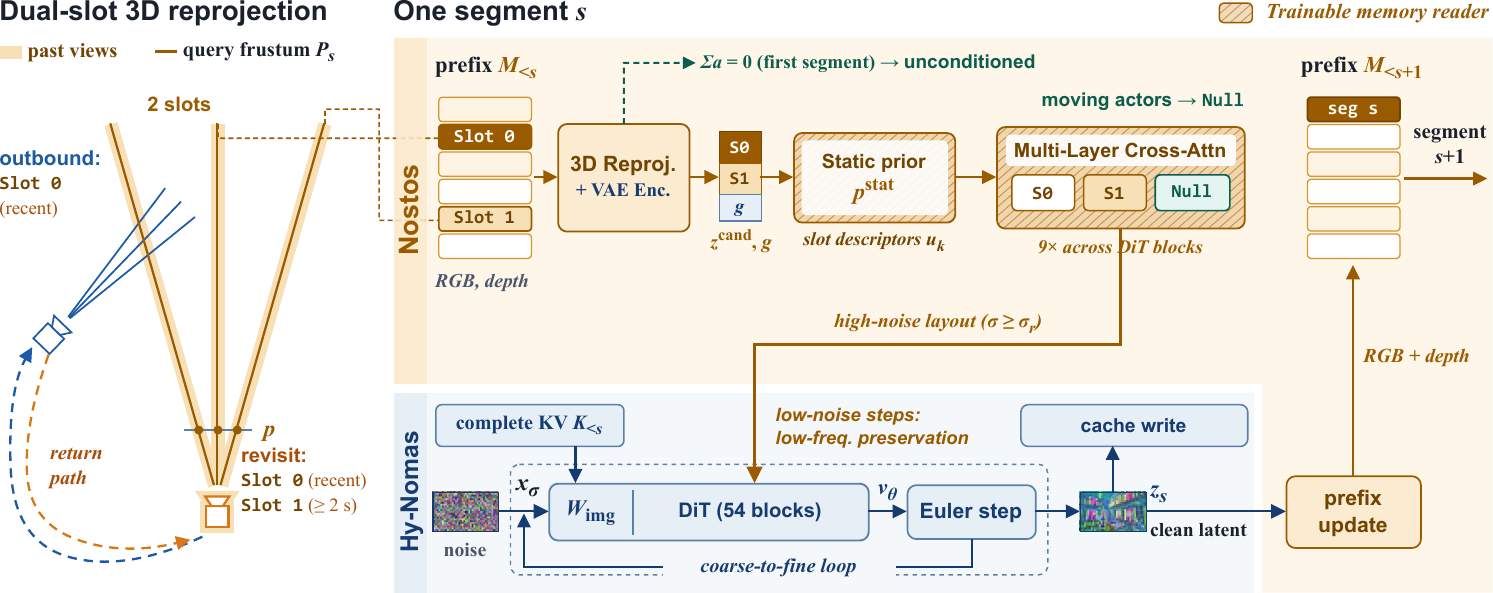}
 \caption{\textbf{Overview of \textcolor{nostosaccent}{\methodname{}} on live segment $s$.}
 With the pretrained Hy-Nomas DiT and complete lifelong KV cache $\kv_{<s}$ held fixed, \methodname{} retrieves
 short-horizon (\texttt{Slot~0}) and long-lag (\texttt{Slot~1}) views by 3D frustum overlap, projects them into live
 poses $P_s$ in pixel space, and re-encodes them with geometric reliability cues $g$. A lightweight reader uses
 static-surface prior $p^{\mathrm{stat}}$ and a learnable \texttt{Null} sink to inject persistent scene structure during
 high-noise layout steps ($\sigma\ge\sigma_r$) while letting moving actors evolve freely. Unconditioned low-noise steps
 then refine sharp detail under low-frequency latent preservation before segment $s$ is appended to $\mem_{<s+1}$.}
 \label{fig:method}
\end{figure}

Past tokens in $\kv_{<s}$ remain in their generation-time viewpoints and therefore do not provide long-horizon scene
persistence. Pasting warped past views directly into a streaming DiT also fails in dynamic scenes: no single past view
covers both local parallax and long-lag loop closure, warping drags moved actors back to outdated poses, and
conditioning every denoising step on imperfect warps blurs fine detail. \kwmethod{\methodname{}} addresses these three
issues without modifying the DiT or its native KV cache (Fig.~\ref{fig:method}) by projecting two complementary
horizons in pixel space before causal encoding (Sec.~\ref{sec:memory}), routing moved subjects to a \texttt{Null} sink
(Sec.~\ref{sec:unified_reader}), and training on leak-free prefixes while restricting conditioning to high-noise layout
formation (Sec.~\ref{sec:training}, details in App.~\ref{sec:impl}).

\subsection{Causal Dual-Slot 3D Ray Reprojection}
\label{sec:memory}

\paragraph{Frustum-overlap retrieval across complementary horizons.}
Camera-pose distance is a poor retrieval metric under general 3D motion: cameras on opposite sides of an orbit sit far
apart yet view the same landmark, whereas an in-place turn beyond the field of view has zero translation yet observes
disjoint regions. Instead, we measure 3D ray-frustum overlap against cached keyframes in $\mem_{<s}$ using monocular
depth and a scale $\alpha^*$ calibrated causally on past outward frames, directly testing whether observed surfaces
re-enter the live frustum $P_s$. Even under frustum overlap, a single candidate pool lets adjacent frames crowd out
distant views needed for loop closure, while retrieving only distant views leaves a parallax gap during continuous turns
(Table~\ref{tab:dev}~(b)). We therefore split retrieval into two complementary horizons:
\begin{itemize}
\item \kwmethod{\texttt{Slot~0} (short-horizon continuity)} selects the highest-overlap views from the immediately
preceding window. Although recent segments sit in $\kv_{<s}$, their tokens remain unaligned with the live pixel grid
during rapid turns and sweeps, so \texttt{Slot~0} provides pixel-registered local parallax anchoring.
\item \kwmethod{\texttt{Slot~1} (long-lag loop closure)} selects the highest-overlap views prior to the recent window,
anchoring wide-angle sweeps and multi-pass returns against accumulated drift.
\end{itemize}

\paragraph{Pixel-space projection before causal encoding.}
If cached tokens were warped directly on the $22\times 40$ latent grid, we could avoid re-encoding, but causal
spatio-temporal video autoencoders entangle spatial patches and adjacent frames nonlinearly. Sub-patch rotations,
foreshortening, and disocclusions are not equivariant in latent space and lose sharpness when pooled on the coarse grid
(Table~\ref{tab:dev}~(c)). We instead warp retrieved views $f^*$ into query poses $P_q$ in full pixel space (via planar
homography under pure rotation, or 3D surface splatting with depth $D_{f^*}$ and scale $\alpha^*$ under translation) and
re-encode them in query frame order. Each candidate latent $z^{\mathrm{cand}}_{n,k}$ then matches the spatio-temporal
receptive field expected by the frozen DiT, accompanied by visibility coverage $c_{n,k}\in[0,1]$, slot availability
$a_{n,k}\in\{0,1\}$, and token support $a_n=\max_k a_{n,k}$ (App.~\ref{sec:impl_inference}).

\paragraph{Class-agnostic causal reliability cues.}
Warped latents alone cannot distinguish a persistent wall from a warped moving actor or a stretched depth edge. External
semantic segmenters also fall short: they miss open-vocabulary stylized avatars and mistakenly erase static parked
vehicles. We obtain class-agnostic reliability cues directly from $\mem_{<s}$ (App.~\ref{sec:impl_math}). Temporal lag,
viewing-ray angle, baseline-to-depth ratio, and depth discontinuities flag geometric stretching, coverage $c_{n,k}$
marks disoccluded borders, and photometric disagreement across past temporal neighbors identifies surfaces that moved
earlier. Each slot carries $[z^{\mathrm{cand}}_{n,k},\,g^{\mathrm{cand}}_{n,k},\,a_{n,k}]$ so downstream layers can
down-weight stretched or dynamic regions. Because view-aligned candidates still contain foreground actors at outdated
poses, they require a selective injection mechanism that transfers static structure into the DiT without overwriting
live motion.

\subsection{Selective Memory Injection}
\label{sec:unified_reader}

Updating a multi-billion-parameter streaming DiT on revisit corpora narrows its open-domain prior and alters unvisited
paths, while overwriting $\kv_{<s}$ corrupts causal self-attention statistics for future segments. \methodname{} keeps
all DiT blocks, the autoencoder, and the unconditioned KV write ($\kv_{<s}\to\kv_{<s+1}$ in Eq.~\eqref{eq:streaming-dit})
frozen, placing its trainable parameters ($0.115\%$ of the DiT, App.~\ref{sec:impl_unified}) in an availability-masked
residual reader that leaves native generation unchanged whenever $\sum_n a_n=0$.

\begin{figure}[!t]
 \centering
 \includegraphics[width=\textwidth]{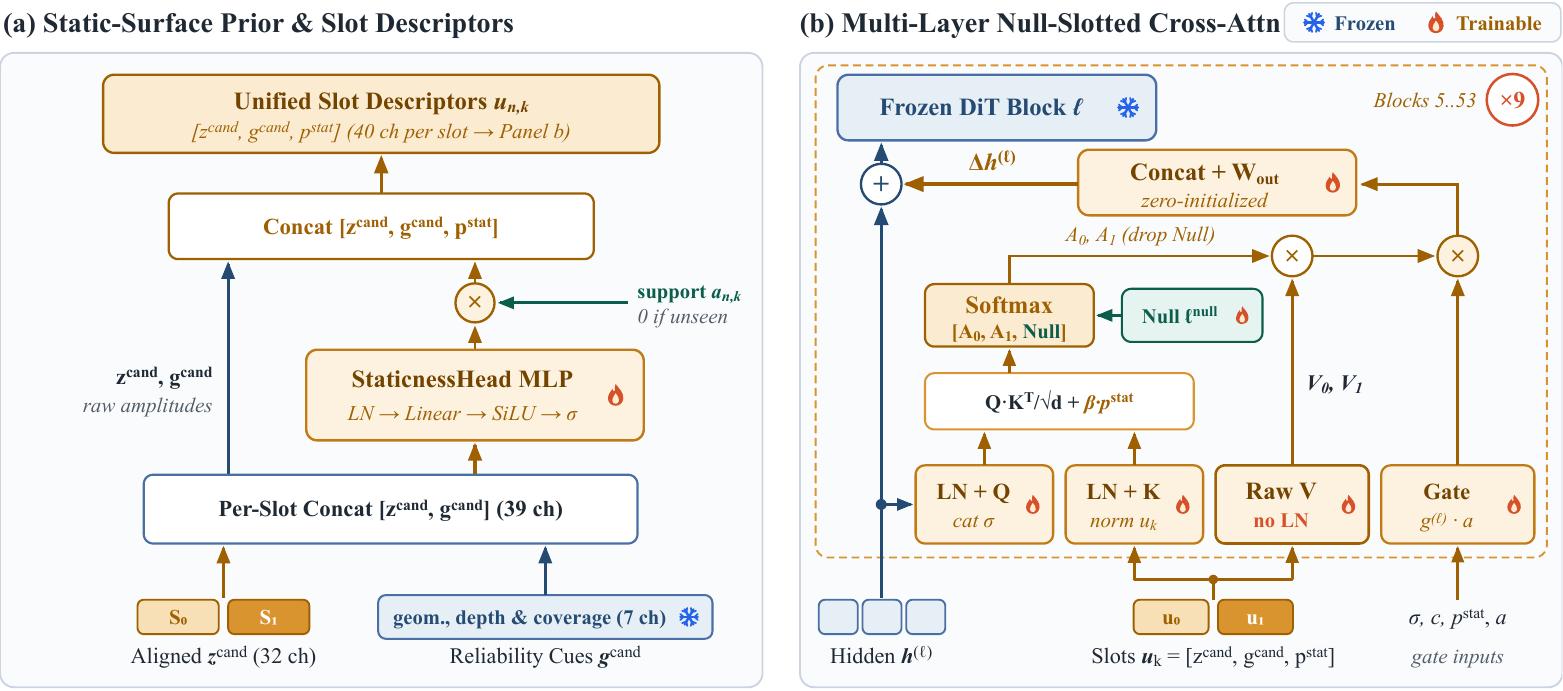}
 \caption{\textbf{Selective memory injection.}
 \textbf{(a)~Noise-invariant static-surface prior:} before cross-attention, static persistence
 $p^{\mathrm{stat}}_{n,k}\in[0,1]$ is estimated from noise-free projected latents and reliability cues
 $[z^{\mathrm{cand}}_{n,k},\,g^{\mathrm{cand}}_{n,k}]$, keeping routing reliable even when DiT states are dominated by
 noise ($\sigma\approx 1$).
 \textbf{(b)~Null-slotted cross-attention (Eq.~\eqref{eq:cross-attn}):} static tokens ($p^{\mathrm{stat}}\approx 1$)
 read from \texttt{Slot~0} and \texttt{Slot~1} through unnormalized values $v^{(\ell)}_{n,k,h}$, whereas moved subjects
 and disoccluded borders ($p^{\mathrm{stat}}\approx 0$) route probability mass to the learnable \texttt{Null} sink
 ($\Delta h^{(\ell)}_n\to 0$).}
 \label{fig:reader_mechanisms}
\end{figure}

\paragraph{Noise-invariant static-surface prior.}
At high diffusion noise ($\sigma\approx 1$), live DiT states $h^{(\ell)}_n$ are dominated by Gaussian noise and lack
semantic structure, making pure query--key matching unreliable at the early steps where global 3D layout forms. Whether
a projected candidate comes from persistent static geometry or a moving or misprojected region, however, is already
apparent in the noise-free candidate and its reliability cues. Before cross-attention, a lightweight head estimates
per-token static persistence $p^{\mathrm{stat}}_{n,k}\in[0,1]$ from $[z^{\mathrm{cand}}_{n,k},\,g^{\mathrm{cand}}_{n,k}]$
(zeroed where $a_{n,k}=0$), supplying a noise-invariant structural prior shared across all reader depths via
$u_{n,k}=[z^{\mathrm{cand}}_{n,k},\,g^{\mathrm{cand}}_{n,k},\,p^{\mathrm{stat}}_{n,k}]$
(Fig.~\ref{fig:reader_mechanisms}a).

\paragraph{Null-slotted cross-attention with amplitude-preserving values.}
Standard cross-attention over retrieved slots forces weights to sum to one across candidates: even when a subject has
moved or both slots hit a disoccluded region, tokens must absorb stale memory features, ghosting or deforming live
actors (Table~\ref{tab:dev}~(a)). A single scalar gate on blended memory also fails when only one horizon has valid
visibility, since it cannot choose between \texttt{Slot~0} and \texttt{Slot~1}. At blocks $\ell\in\mathcal L_{\mathrm{attn}}$,
we append a learnable \texttt{Null} sink of zero residual value to the attention simplex, handling multi-horizon
selection and dynamic foreground release within one distribution $A^{(\ell)}_{n,h}\in\Delta^2$
(Fig.~\ref{fig:reader_mechanisms}b). With unavailable slots ($a_{n,k}=0$) masked to $-\infty$, routing and residual
updates take the form
\begin{align}
 A^{(\ell)}_{n,h} &= \mathrm{softmax}\!\left(\left[
 \frac{q^{(\ell)}_{n,h}\cdot k^{(\ell)}_{n,0,h}}{\sqrt{d_h}}+\beta^{(\ell)}_h p^{\mathrm{stat}}_{n,0},\;
 \frac{q^{(\ell)}_{n,h}\cdot k^{(\ell)}_{n,1,h}}{\sqrt{d_h}}+\beta^{(\ell)}_h p^{\mathrm{stat}}_{n,1},\;
 \ell^{\mathrm{null},(\ell)}_h\right]\right), \nonumber\\
 \Delta h^{(\ell)}_n &= a_n\, W^{(\ell)}_{\mathrm{out}}\!\left(\mathrm{Concat}_h\!\left[
 g^{(\ell)}_{n,h}\sum_{k=0}^{1} A^{(\ell)}_{n,h,k}\,v^{(\ell)}_{n,k,h}\right]\right).
 \label{eq:cross-attn}
\end{align}
Static landmarks ($p^{\mathrm{stat}}\approx 1$) raise memory logits through $\beta^{(\ell)}_h p^{\mathrm{stat}}_{n,k}$
to favor the better-aligned horizon, while moved subjects and disoccluded borders ($p^{\mathrm{stat}}\approx 0$) shift
mass onto $\ell^{\mathrm{null},(\ell)}_h$ ($\Delta h^{(\ell)}_n\to 0$) so those tokens evolve under native text and
camera control. Queries (conditioned on $\sigma$) and keys use LayerNorm to stabilize logits across DiT depths, but
\kwconcept{values $v^{(\ell)}_{n,k,h}$ project unnormalized $u_{n,k}$}: LayerNorm on values would strip away the
contrast and channel-wise latent scale calibrated by the causal autoencoder, whereas linear projections preserve
regional exposure and color under gate $g^{(\ell)}_{n,h}\in(0,1)$ and zero-initialized $W^{(\ell)}_{\mathrm{out}}$
(App.~\ref{sec:impl_math}). The layer-averaged gated slot weight defines an effective reuse probability $\bar r_{n,k}$
(Eq.~\eqref{eq:eff-reuse}). Because this reader and its \texttt{Null} sink start zero-initialized on a frozen DiT, they
require causal supervision and a step schedule that separate static recall from low-noise detail synthesis.

\subsection{Causal Prefix Learning and Coarse-to-Fine Conditioning}
\label{sec:training}

\begin{figure}[!t]
 \centering
 \includegraphics[width=\textwidth]{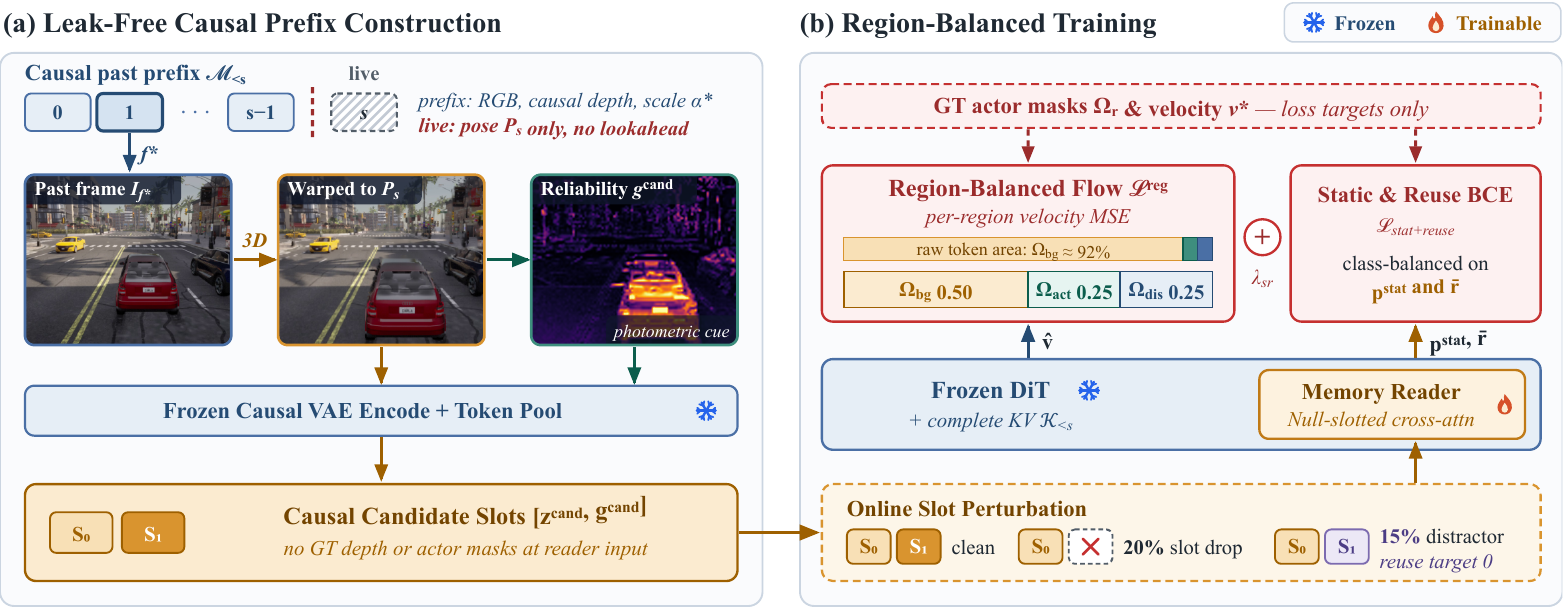}
 \caption{\textbf{Causal prefix construction and region-balanced training.}
 \textbf{(a)~Closing the train--test geometry gap:} causal past prefixes ($<s$) supply dual-slot 3D reprojections and
 reliability cues $g^{\mathrm{cand}}$ without exposing oracle geometry or actor masks at the reader input.
 \textbf{(b)~Preventing background dominance and routing collapse:} single-slot dropout and cross-episode distractors
 regularize horizon selection, while region-balanced flow and reuse losses (Eq.~\eqref{eq:stage2-loss}) equalize static
 background recall and dynamic actor synthesis.}
 \label{fig:causal_training}
\end{figure}

\paragraph{Closing the train--test geometry gap via causal prefixes.}
A reader trained on ground-truth depths, full-sequence scales, or oracle actor masks learns to expect artifact-free
warps that do not exist during online rollouts. We construct every training candidate, scale $\alpha^*$, and cue
strictly from causal past prefixes $<s$ along 3D revisit trajectories, using ground-truth depth and actor masks only in
the loss (Fig.~\ref{fig:causal_training}a, App.~\ref{sec:impl}). Since \texttt{Slot~0} and \texttt{Slot~1} often agree
on smooth paths, we randomly drop individual slots so each horizon works on its own, and replace \texttt{Slot~1} with
cross-episode distractors (zero reuse target) so \texttt{Null} learns to reject false-positive scene matches
(Fig.~\ref{fig:causal_training}b).

\paragraph{Preventing background dominance and routing collapse.}
Static background covers $\sim 92\%$ of video tokens while moving foreground actors occupy $\sim 3$--$5\%$, so uniform
flow-matching MSE gives dynamic regions negligible gradient weight and rewards copying backgrounds even when actors
freeze. We partition tokens into static background $\Omega_{\mathrm{bg}}$, moving actors $\Omega_{\mathrm{act}}$, and
disocclusions $\Omega_{\mathrm{dis}}$ with normalized weights $\tilde\omega_r$ ($0.50/0.25/0.25$ over non-empty
partitions) to balance static recall against live actor synthesis (Fig.~\ref{fig:causal_training}b):
\begin{equation}
 \mathcal L = \sum_{r\in\{\mathrm{bg},\mathrm{act},\mathrm{dis}\}} \frac{\tilde\omega_r}{|\Omega_r|}\sum_{n\in\Omega_r}\|\hat v_n - v^*_n\|_2^2
 \;+\; \lambda_{\mathrm{sr}}\,\mathcal L_{\mathrm{stat+reuse}}.
 \label{eq:stage2-loss}
\end{equation}
Even with region balancing, velocity error alone leaves routing ambiguous early in optimization: ignoring memory avoids
actor penalties, while copying everywhere lowers background MSE right away. We add a class-balanced cross-entropy term
$\mathcal L_{\mathrm{stat+reuse}}$ on $p^{\mathrm{stat}}$ and effective reuse $\bar r$ to break this symmetry without
hand-tuned inference thresholds (App.~\ref{sec:impl_math}).

\paragraph{Bridging dense noise representation and few-step streaming sampling.}
Training from scratch on a few-step distilled backbone restricts supervision to a handful of discrete noise nodes, which
is too sparse to learn a calibrated static-surface prior; yet a reader trained only across continuous noise
$\sigma\in(0,1)$ on the base DiT degrades under the large Euler steps of few-step inference
(Table~\ref{tab:dev}~(d)). Two-stage training bridges this gap without knowledge distillation: Stage~1 optimizes
Eq.~\eqref{eq:stage2-loss} across continuous $\sigma\in(0,1)$ on the base backbone, and Stage~2 briefly calibrates the
reader on the discrete Euler nodes of the streaming backbone under the same objective
(Fig.~\ref{fig:stats_analysis}b, App.~\ref{sec:impl}).

\paragraph{Decoupling high-noise layout recall from low-noise detail synthesis.}
Under the squared error in Eq.~\eqref{eq:stage2-loss}, slight depth or pose misalignment causes the conditional
expectation to average competing spatial translations. At high noise ($\sigma\ge\sigma_r$), flow trajectories establish
global 3D layout, so averaging anchors revisited structure; at low noise ($\sigma<\sigma_r$), trajectories resolve fine
surface texture, where averaging blurs detail. We therefore condition the DiT only for $\sigma\ge\sigma_r$ to anchor
\emph{what goes where}, and leave the unconditioned DiT to synthesize crisp detail for $\sigma<\sigma_r$. To prevent
unconditioned low-noise steps from drifting in regional exposure or color relative to the handoff estimate
$\hat z_{\sigma_r}$, each low-noise step restores the coarse spatial mean of $\hat z_{\sigma_r}$ while keeping native
high-frequency detail:
\begin{equation}
 \hat z_\sigma \leftarrow \hat z_\sigma + B(\hat z_{\sigma_r}) - B(\hat z_\sigma),
 \label{eq:tone-hold}
\end{equation}
where $B(\cdot)$ is a spatial low-pass block-mean operator on the latent grid (App.~\ref{sec:impl_inference}).

\section{Experiments}
\label{sec:experiments}
We evaluate \methodname{} against online interactive streaming world models on third-person worlds initialized from
single images, text prompts, and simulator segments (Sec.~\ref{sec:third_person}), first-person exploration
(Sec.~\ref{sec:first_person}), and controlled ablations (Sec.~\ref{sec:controls}). All rollouts use the same fixed
\texttt{ProjectedMemoryReader} checkpoint and high-noise conditioning schedule with low-frequency latent preservation
(Sec.~\ref{sec:training}, Apps.~\ref{sec:impl}--\ref{sec:exp_setup}).

\subsection{Experimental Setup}
\label{sec:setup}
\paragraph{Third-person benchmarks.}
In Sec.~\ref{sec:third_person}, we qualitatively evaluate single-image-initialized third-person worlds, and introduce a
quantitative \kwconcept{game-world revisit suite} of 21 text-initialized worlds (14 custom-designed scenes and 7
third-person entries from \texttt{Hy-Nomas-Bench}). Across 84 trials, each world is tested on four pose-returning
camera loops: $110^\circ$ partial orbits, $110^\circ$ look-away turns, full driving or walking laps, and $360^\circ$
orbits (App.~\ref{sec:tp_game_suite}). We further evaluate on 43 held-out native-HD CARLA \citep{carla} \texttt{Town07}
revisit episodes with rendered ground truth, continued causally from their first segment under text and camera commands
(Table~\ref{tab:tp_worlds}).

\paragraph{First-person benchmarks.}
First-person prompts and camera trajectories come from WorldScore \citep{worldscore}, covering 12 development prompts
(2 seeds each, 24 trials) and 44 unseen held-out prompts (4 seeds each, 176 trials, whose first seed forms the
44-world public benchmark). Additional suites test variable-speed, detoured, off-pose, multi-branch, and wide-yaw
trajectories (Sec.~\ref{sec:first_person}, App.~\ref{sec:fp_paths}).

\paragraph{Baselines and metrics.}
We compare against online interactive streaming world models: native Hy-Nomas under paired random seeds, as well as
Matrix-Game~3.5 \citep{matrixgame35}, Memorizon \citep{memorizon}, and streaming SANA-WM \citep{sanawm} conditioned on
the shared initial frame~0 and driven along matched metric camera trajectories (App.~\ref{sec:baselines}). First-person
rollouts measure \kwconcept{revisit fidelity} via endpoint PSNR, SSIM \citep{ssim}, and LPIPS \citep{lpips} together
with pose-matched route PSNR and LPIPS. For \kwconcept{action controllability}, we report cumulative outbound pixel
displacement (\emph{Path}), frame-0-to-turnaround LPIPS (\emph{Turn}), and the count of rollouts ending closer in LPIPS
to frame~0 than at the turnaround (\emph{Closer}). Third-person rollouts measure background fidelity outside foreground
masks (\emph{BG} PSNR and LPIPS against the first visit or rendered ground truth), alongside \emph{Turn} and
\emph{Closer}. Foreground quality is evaluated by DINOv2 \citep{dinov2} subject crop similarity (\emph{Subj.\ DINO}),
within-mask frame-to-frame motion (\emph{Subj.\ mot.}\ / \emph{Live Mot.}), and revisit-to-first-visit luma
Laplacian-variance ratio (\emph{Sharp.}, where $1.0$ matches first-visit crispness, App.~\ref{sec:exp_setup}).
Wall-clock runtimes are measured on a single NVIDIA H100 GPU.

\subsection{Third-Person Interactive Worlds}
\label{sec:third_person}\label{sec:image_ref}
\begin{figure*}[p]
 \centering
 \input{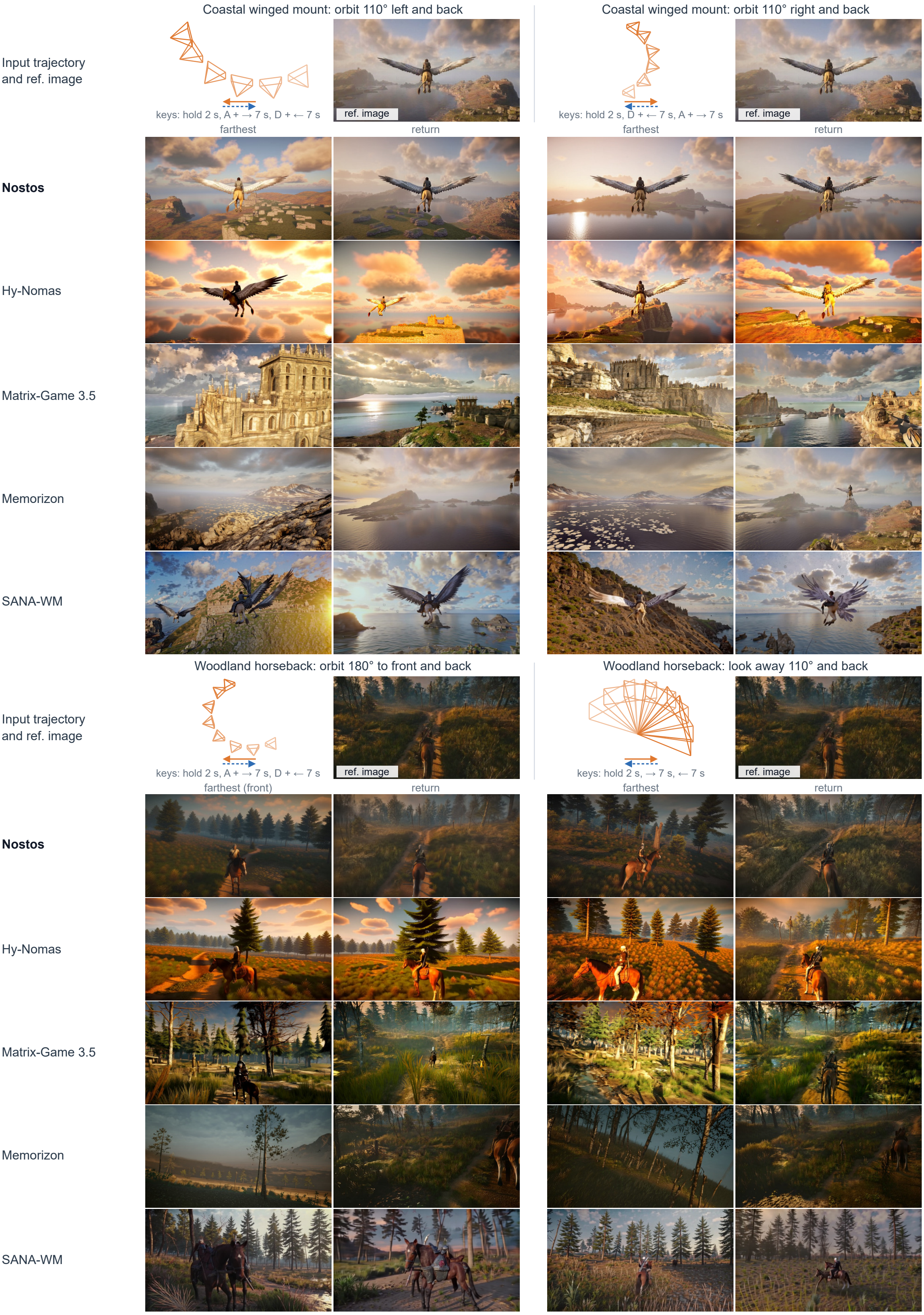}
 \vspace{-6pt}
 \caption{\textbf{Image-referenced third-person worlds} (2\,s hold + 14\,s excursion). Starting from a single reference
 image, \methodname{} synthesizes $110^\circ$--$180^\circ$ novel views of the protagonist and recovers the initial
 coastal and woodland scenes, while online streaming baselines abandon the input style, lose the aerial mount, or
 duplicate the horse.}
 \label{fig:qual_img_ref}
\end{figure*}

\begin{figure*}[!tp]
 \centering
 \input{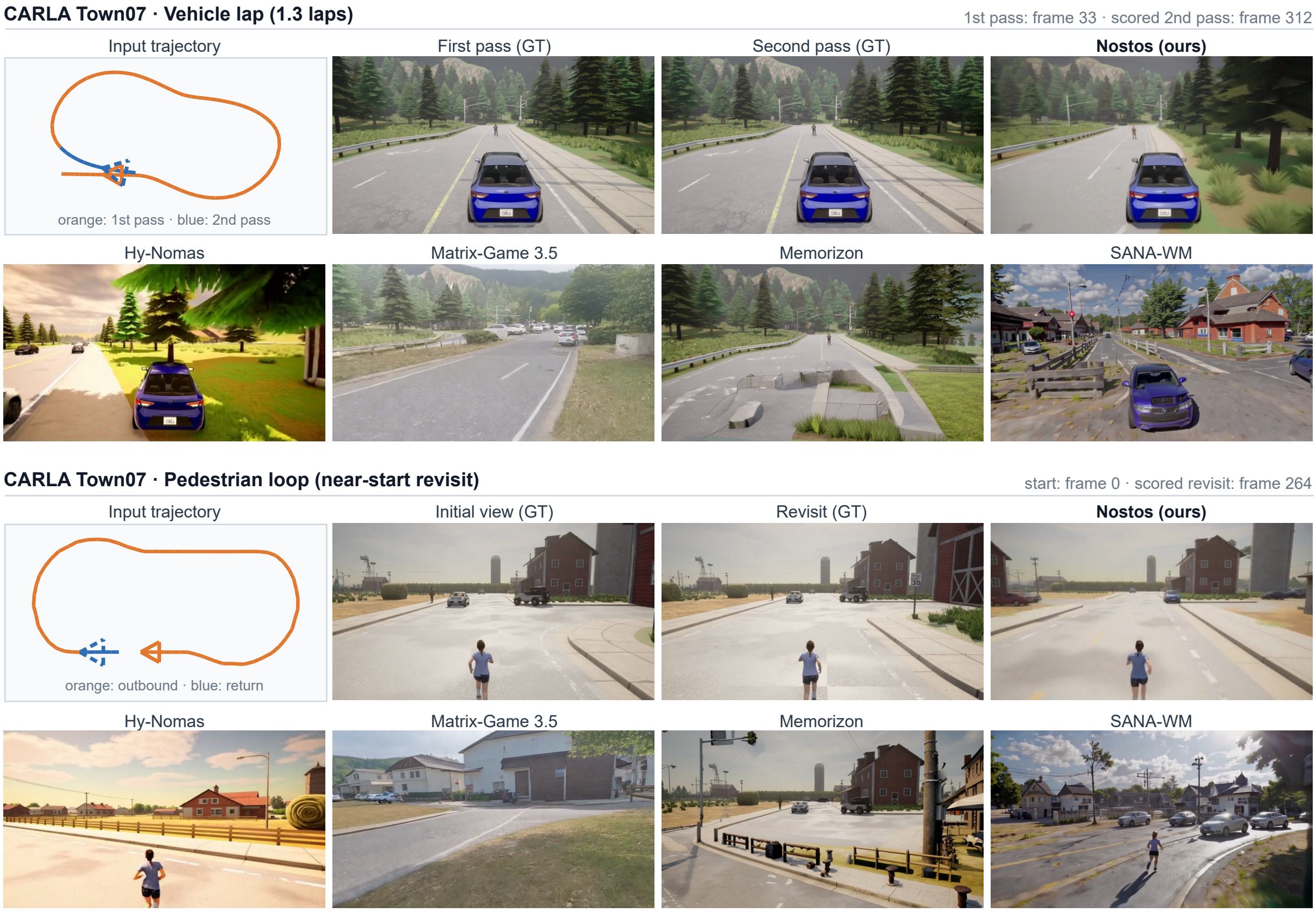}
 \caption{\textbf{Ground-truth revisit comparison on held-out CARLA \textup{\texttt{Town07}} loops.}
 Hy-Nomas and \methodname{} continue causally from segment~0, while external baselines condition on rendered frame~0
 under exact simulator extrinsics. At the revisit pose, \methodname{} restores the ground-truth roadway, distant
 landmarks, and centered actor where baselines lose the subject or hallucinate roadside buildings.}
 \label{fig:qual_tp_carla}
\end{figure*}

In dynamic third-person environments, \methodname{} maintains long-horizon scene persistence across camera excursions
while keeping foreground characters and vehicles coherent and mobile. It generalizes to single-image-initialized worlds
without retraining, and outperforms native lifelong-KV generation and frame-0-conditioned online streaming world models
in revisit fidelity and subject consistency across text-started game worlds and ground-truth simulator loops
(Tables~\ref{tab:tp_game} and~\ref{tab:tp_worlds}, Figs.~\ref{fig:qual_img_ref}--\ref{fig:qual_tp_carla}).

\paragraph{Image-referenced worlds.}
Without retraining, \methodname{} initializes action-controlled third-person worlds from a single reference image
by seeding $\kv_{<1}$ and $\mem_{<1}$ with a $2$\,s stationary hold, while external streaming baselines condition
directly on the shared initial frame (App.~\ref{sec:tp_game_suite}). In Fig.~\ref{fig:qual_img_ref}, native Hy-Nomas
leaves the reference domain once camera motion begins and drifts into oversaturated cartoon landscapes.
Frame-0-conditioned baselines keep coarse color palettes, but fail to hold both 3D layout and a single coherent
protagonist across wide excursions: Matrix-Game~3.5 adds stone ramparts over the bay and shifts dusk woods into
daylight, Memorizon dissolves the winged mount into sea mist and clips the horse rider, and SANA-WM warps the coastline
or duplicates the horse. \methodname{} preserves the reference lighting and terrain throughout, generates coherent side
and $180^\circ$ front-facing views of the subject, and recovers the starting viewpoint and scene layout.

\begin{table*}[!t]
\centering\footnotesize
\setlength{\tabcolsep}{3pt}
\caption{\textbf{Game-world revisit suite across four pose-returning camera loops} (21 text-started worlds, 84 trials).
Revisited frames are scored against the earlier frame at the same commanded pose within the same rollout.
$^\dagger$Conditioned on shared frame~0, whereas Hy-Nomas and \methodname{} start from text alone. For Hy-Nomas,
\emph{Sharp.} compares drifted scenes, and \emph{Subj.\ mot.} omits trials without a detected revisit subject ($70$ and
$83$ of $84$ trials for Matrix-Game~3.5 and Memorizon).}
\label{tab:tp_game}
\begin{tabularx}{\textwidth}{@{}ll>{\hsize=1.130\hsize\linewidth=\hsize\centering\arraybackslash}X>{\hsize=1.283\hsize\linewidth=\hsize\centering\arraybackslash}X>{\hsize=0.804\hsize\linewidth=\hsize\centering\arraybackslash}X>{\hsize=0.543\hsize\linewidth=\hsize\centering\arraybackslash}X>{\hsize=0.696\hsize\linewidth=\hsize\centering\arraybackslash}X>{\hsize=1.413\hsize\linewidth=\hsize\centering\arraybackslash}X>{\hsize=1.130\hsize\linewidth=\hsize\centering\arraybackslash}X@{}}
\toprule
Camera path (trials) & Method & BG PSNR$\uparrow$ & BG LPIPS$\downarrow$ & Closer$\uparrow$ & Turn & Sharp. & Subj.\ DINO$\uparrow$ & Subj.\ mot.\\
\midrule
\multirow{5}{*}{Orbit $110^\circ$ and back (27)} & Matrix-Game 3.5$^\dagger$ & 15.06 & 0.362 & \textbf{27 / 27} & 0.706 & 1.45 & 0.823 & 0.161\\
 & Memorizon$^\dagger$ & 13.09 & 0.495 & \textbf{27 / 27} & 0.687 & 1.16 & 0.808 & 0.164\\
 & SANA-WM$^\dagger$ & 14.13 & 0.560 & \textbf{27 / 27} & 0.677 & 0.88 & 0.743 & 0.093\\
 & Hy-Nomas & 11.32 & 0.564 & 20 / 27 & 0.641 & 1.81 & 0.846 & 0.139\\
 & \cellcolor{ourrow}\methodname{} (ours) & \cellcolor{ourrow}\textbf{16.96} & \cellcolor{ourrow}\textbf{0.322} & \cellcolor{ourrow}\textbf{27 / 27} & \cellcolor{ourrow}0.621 & \cellcolor{ourrow}1.03 & \cellcolor{ourrow}\textbf{0.898} & \cellcolor{ourrow}0.087\\
\cmidrule(l){1-9}
\multirow{5}{*}{Look away $110^\circ$ and back (20)} & Matrix-Game 3.5$^\dagger$ & 15.66 & 0.310 & \textbf{20 / 20} & 0.717 & 1.70 & 0.830 & 0.208\\
 & Memorizon$^\dagger$ & 14.93 & 0.411 & \textbf{20 / 20} & 0.684 & 1.08 & 0.844 & 0.188\\
 & SANA-WM$^\dagger$ & 14.69 & 0.545 & \textbf{20 / 20} & 0.679 & 0.98 & 0.726 & 0.116\\
 & Hy-Nomas & 11.41 & 0.567 & 17 / 20 & 0.641 & 2.43 & 0.811 & 0.112\\
 & \cellcolor{ourrow}\methodname{} (ours) & \cellcolor{ourrow}\textbf{19.13} & \cellcolor{ourrow}\textbf{0.251} & \cellcolor{ourrow}\textbf{20 / 20} & \cellcolor{ourrow}0.635 & \cellcolor{ourrow}0.99 & \cellcolor{ourrow}\textbf{0.892} & \cellcolor{ourrow}0.123\\
\cmidrule(l){1-9}
\multirow{5}{*}{Lap, then a second pass (22)} & Matrix-Game 3.5$^\dagger$ & 13.05 & 0.534 & \textbf{22 / 22} & 0.734 & 1.49 & 0.596 & 0.198\\
 & Memorizon$^\dagger$ & \textbf{14.89} & \textbf{0.393} & \textbf{22 / 22} & 0.727 & 1.36 & 0.796 & 0.199\\
 & SANA-WM$^\dagger$ & 13.25 & 0.628 & 16 / 22 & 0.694 & 1.48 & 0.692 & 0.103\\
 & Hy-Nomas & \pz9.69 & 0.676 & \pz6 / 22 & 0.642 & 2.31 & 0.747 & 0.119\\
 & \cellcolor{ourrow}\methodname{} (ours) & \cellcolor{ourrow}14.49 & \cellcolor{ourrow}0.480 & \cellcolor{ourrow}21 / 22 & \cellcolor{ourrow}0.625 & \cellcolor{ourrow}0.78 & \cellcolor{ourrow}\textbf{0.836} & \cellcolor{ourrow}0.083\\
\cmidrule(l){1-9}
\multirow{5}{*}{Full orbit, then a second pass (15)} & Matrix-Game 3.5$^\dagger$ & 12.82 & 0.530 & \textbf{15 / 15} & 0.720 & 1.56 & 0.603 & 0.160\\
 & Memorizon$^\dagger$ & 13.48 & 0.477 & \textbf{15 / 15} & 0.690 & 1.25 & 0.717 & 0.184\\
 & SANA-WM$^\dagger$ & 12.76 & 0.651 & \textbf{15 / 15} & 0.714 & 1.32 & 0.663 & 0.084\\
 & Hy-Nomas & 10.56 & 0.634 & \pz3 / 15 & 0.610 & 1.52 & 0.795 & 0.124\\
 & \cellcolor{ourrow}\methodname{} (ours) & \cellcolor{ourrow}\textbf{14.90} & \cellcolor{ourrow}\textbf{0.475} & \cellcolor{ourrow}14 / 15 & \cellcolor{ourrow}0.603 & \cellcolor{ourrow}0.70 & \cellcolor{ourrow}\textbf{0.836} & \cellcolor{ourrow}0.088\\
\cmidrule(l){1-9}
\multirow{5}{*}{All four paths (84)} & Matrix-Game 3.5$^\dagger$ & 14.28 & 0.425 & \textbf{84 / 84} & 0.718 & 1.54 & 0.726 & 0.183\\
 & Memorizon$^\dagger$ & 14.07 & 0.445 & \textbf{84 / 84} & 0.697 & 1.21 & 0.797 & 0.183\\
 & SANA-WM$^\dagger$ & 13.79 & 0.590 & 78 / 84 & 0.688 & 1.14 & 0.712 & 0.099\\
 & Hy-Nomas & 10.78 & 0.607 & 46 / 84 & 0.635 & 2.03 & 0.803 & 0.125\\
 & \cellcolor{ourrow}\methodname{} (ours) & \cellcolor{ourrow}\textbf{16.46} & \cellcolor{ourrow}\textbf{0.374} & \cellcolor{ourrow}82 / 84 & \cellcolor{ourrow}0.622 & \cellcolor{ourrow}0.90 & \cellcolor{ourrow}\textbf{0.869} & \cellcolor{ourrow}0.095\\
\bottomrule
\end{tabularx}
\end{table*}

\begin{table}[!t]
\centering\footnotesize
\setlength{\tabcolsep}{3pt}
\caption{\textbf{Ground-truth third-person revisit evaluation on held-out CARLA \texttt{Town07}} (43 episodes).
Generated revisits are scored against rendered ground truth outside ground-truth moving-actor masks, \emph{Subj.\ DINO}
compares subject crops against frame~0, and \emph{Live Mot.} measures frame-to-frame L1 difference inside foreground
masks across the revisit segment. $^\dagger$Conditioned on rendered frame~0, whereas Hy-Nomas and \methodname{}
continue causally from segment~0.}
\label{tab:tp_worlds}
\begin{tabularx}{\textwidth}{@{}ll>{\hsize=0.924\hsize\linewidth=\hsize\centering\arraybackslash}X>{\hsize=1.049\hsize\linewidth=\hsize\centering\arraybackslash}X>{\hsize=1.156\hsize\linewidth=\hsize\centering\arraybackslash}X>{\hsize=0.871\hsize\linewidth=\hsize\centering\arraybackslash}X@{}}
\toprule
Trajectory group (episodes) & Method & BG PSNR$\uparrow$ & BG LPIPS$\downarrow$ & Subj.\ DINO$\uparrow$ & Live Mot.\\
\midrule
\multirow{5}{*}{Car \& motorcycle laps, $1.3$ laps (22)} & Matrix-Game 3.5$^\dagger$ & 13.14 & 0.601 & 0.549 & 0.0346\\
 & Memorizon$^\dagger$ & 12.86 & 0.587 & 0.880 & 0.0343\\
 & SANA-WM$^\dagger$ & 11.56 & 0.678 & 0.606 & 0.0275\\
 & Hy-Nomas & \pz8.07 & 0.768 & 0.813 & 0.0244\\
 & \cellcolor{ourrow}\methodname{} (ours) & \cellcolor{ourrow}\textbf{14.85} & \cellcolor{ourrow}\textbf{0.559} & \cellcolor{ourrow}\textbf{0.920} & \cellcolor{ourrow}0.0112\\
\cmidrule(l){1-6}
\multirow{5}{*}{Walker \& bicycle loops, near start (21)} & Matrix-Game 3.5$^\dagger$ & 12.58 & 0.652 & 0.408 & 0.0300\\
 & Memorizon$^\dagger$ & 12.91 & 0.629 & 0.786 & 0.0327\\
 & SANA-WM$^\dagger$ & 10.72 & 0.729 & 0.568 & 0.0450\\
 & Hy-Nomas & \pz9.05 & 0.743 & 0.779 & 0.0276\\
 & \cellcolor{ourrow}\methodname{} (ours) & \cellcolor{ourrow}\textbf{14.05} & \cellcolor{ourrow}\textbf{0.598} & \cellcolor{ourrow}\textbf{0.865} & \cellcolor{ourrow}0.0184\\
\cmidrule(l){1-6}
\multirow{5}{*}{All revisit episodes (43)} & Matrix-Game 3.5$^\dagger$ & 12.87 & 0.626 & 0.480 & 0.0323\\
 & Memorizon$^\dagger$ & 12.88 & 0.608 & 0.834 & 0.0335\\
 & SANA-WM$^\dagger$ & 11.15 & 0.703 & 0.587 & 0.0360\\
 & Hy-Nomas & \pz8.55 & 0.756 & 0.797 & 0.0260\\
 & \cellcolor{ourrow}\methodname{} (ours) & \cellcolor{ourrow}\textbf{14.46} & \cellcolor{ourrow}\textbf{0.578} & \cellcolor{ourrow}\textbf{0.893} & \cellcolor{ourrow}0.0147\\
\bottomrule
\end{tabularx}
\end{table}

\begin{figure*}[p]
 \centering
 \input{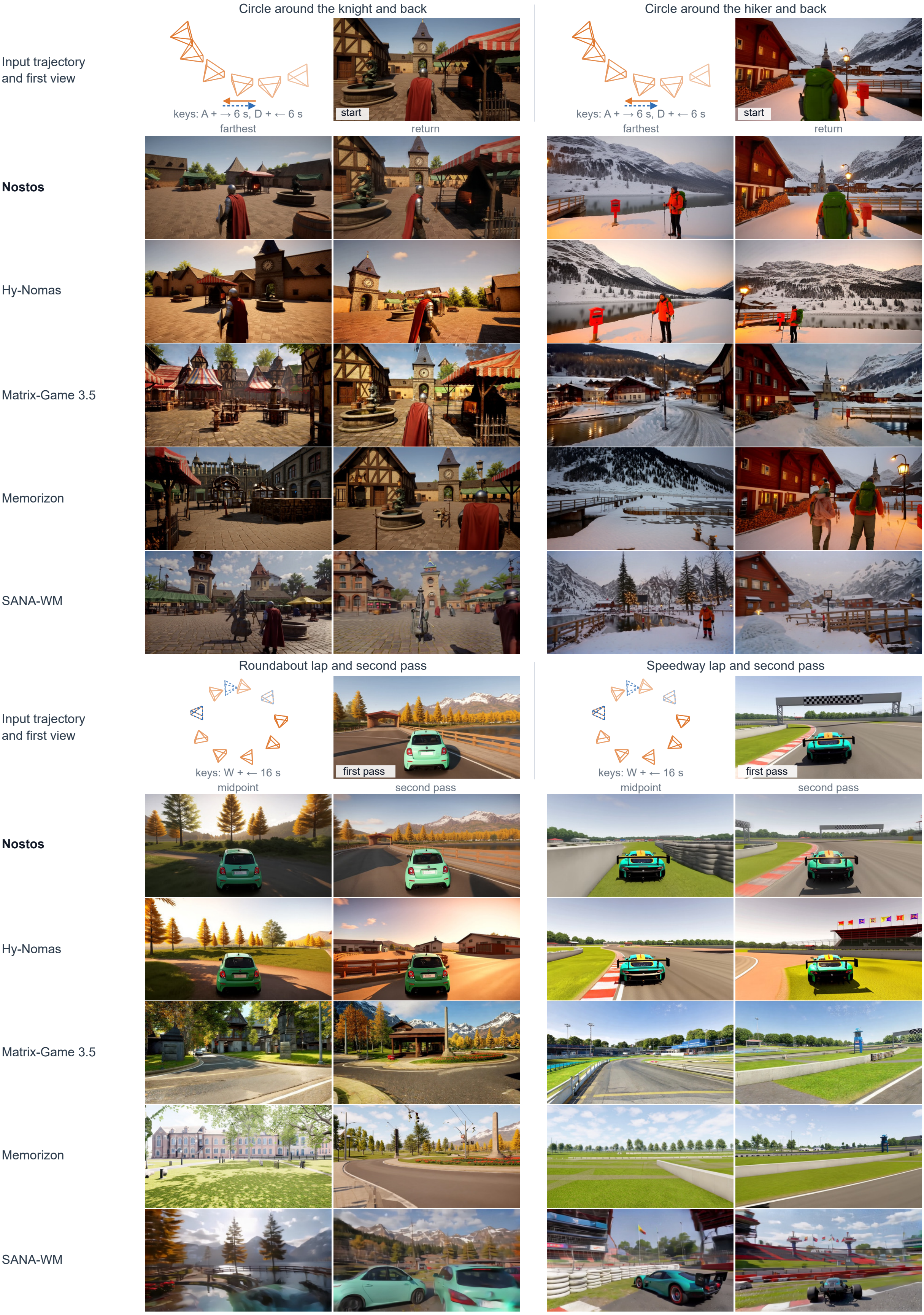}
 \vspace{-6pt}
  \caption{\textbf{Third-person game worlds across four pose-returning camera loops} (orange: outbound/first pass,
  dashed blue: return/second pass). Hy-Nomas drifts to new places, and Matrix-Game~3.5, Memorizon, and SANA-WM drop,
  duplicate, or restyle foreground subjects; \methodname{} keeps both scene geometry and a coherent moving subject.}
  \label{fig:qual_tp_worlds}
\end{figure*}

\begin{figure*}[p]
 \ContinuedFloat
 \centering
 \input{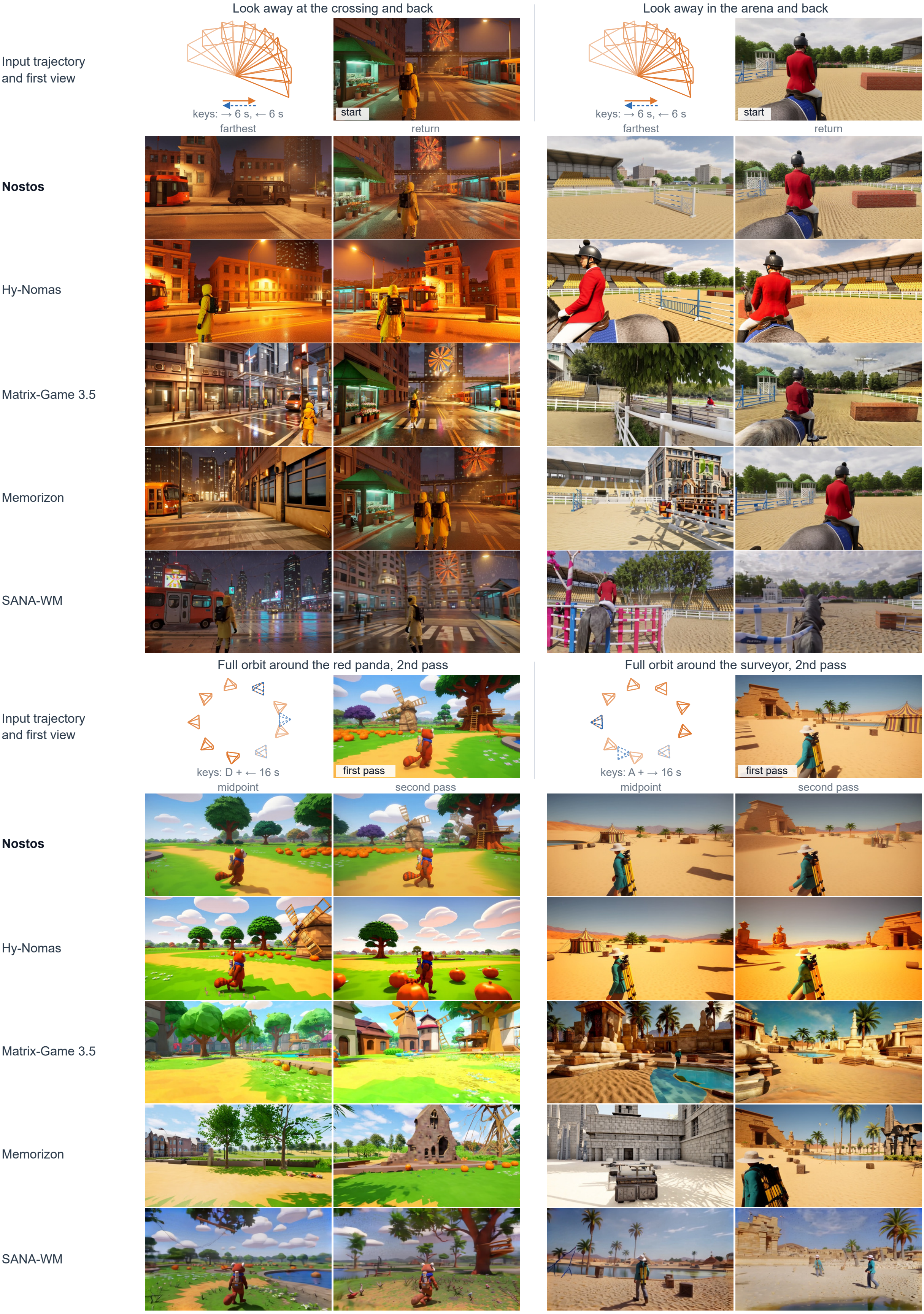}
 \vspace{-6pt}
 \caption{\textbf{Third-person game worlds (continued):} $110^\circ$ in-place look-away turns and $360^\circ$ full orbits.}
\end{figure*}

\paragraph{Loop closure and subject survival in text-started game worlds.}
Initialized from text alone, \methodname{} closes all four families of pose-returning game loops while largely
preserving the tracked subject. In Table~\ref{tab:tp_game}, native Hy-Nomas retains its full KV cache yet fails nearly
all unidirectional long-lag loops, with \emph{Closer} dropping to $6/22$ on laps and $3/15$ on $360^\circ$ orbits.
Under matched outbound excursion (\emph{Turn} $0.622$ vs.\ $0.635$), \methodname{} closes $82/84$ trials, improving
paired background PSNR by $+5.68\pm 0.23$\,dB and background LPIPS by $-0.233\pm 0.011$ across all $84/84$ trials while
retaining $0.90$ of first-visit sharpness. Even though Matrix-Game~3.5, Memorizon, and SANA-WM condition directly on
frame~0, \methodname{} beats all three across the 84 trials by $+2.18\pm 0.20$\,dB ($73/84$ wins), $+2.39\pm 0.30$\,dB
($72/84$ wins), and $+2.68\pm 0.21$\,dB ($82/84$ wins) in background PSNR ($-0.051$ to $-0.216$ in LPIPS), and reaches
the highest subject consistency in every path family (\emph{Subj.\ DINO} $0.869$ vs.\ $0.712$--$0.797$). External
baselines degrade sharply on full laps and $360^\circ$ orbits, where Matrix-Game~3.5's \emph{Subj.\ DINO} falls from
$0.830$ to $0.596$--$0.603$: Matrix-Game~3.5 and Memorizon lose the followed subject in $316$ and $284$ of $672$ revisit
frames, compared with $75$ for \methodname{} (Fig.~\ref{fig:qual_tp_worlds}). Memorizon reaches lower self-referenced
background LPIPS on laps ($0.393$ vs.\ $0.480$) only because keeping frame~0 permanently in attention pulls forward
views toward initial scene textures even after the car vanishes or leaves the road. Dual-slot 3D projection closes both
retraced and full-circuit third-person loops while maintaining high subject consistency.

\paragraph{Ground-truth verification in CARLA \texttt{Town07}.}
Against rendered simulator ground truth, \methodname{} recovers accurate 3D scene geometry rather than self-consistent
appearance drift. Across all 43 unseen \texttt{Town07} revisit episodes (Table~\ref{tab:tp_worlds}), \methodname{}
beats Hy-Nomas in $43/43$ episodes by $+5.91\pm 0.27$\,dB in background PSNR ($+6.78\pm 0.26$\,dB on vehicle laps and
$+5.00\pm 0.38$\,dB on walker/bicycle loops) and $-0.178\pm 0.010$ in LPIPS. It also outperforms frame-0-conditioned
Matrix-Game~3.5, Memorizon, and SANA-WM by $+1.60\pm 0.24$\,dB ($39/43$ wins), $+1.58\pm 0.28$\,dB ($38/43$ wins), and
$+3.31\pm 0.24$\,dB ($42/43$ wins), winning $21/22$ vehicle laps ($+1.99\pm 0.30$\,dB over Memorizon) and reaching the
highest subject consistency (\emph{Subj.\ DINO} $0.893$ vs.\ $0.480$--$0.834$). In Fig.~\ref{fig:qual_tp_carla}, native
Hy-Nomas drifts into stylized rural scenes, SANA-WM hallucinates suburban streets, and Matrix-Game~3.5 and Memorizon
drop the followed car or runner while distorting curbs and barriers; \methodname{} restores the ground-truth roadway,
distant landmarks, and moving actor across both vehicle laps and pedestrian loops.

\subsection{First-Person Interactive Exploration}
\label{sec:first_person}
\begin{figure*}[!tp]
 \centering
 \input{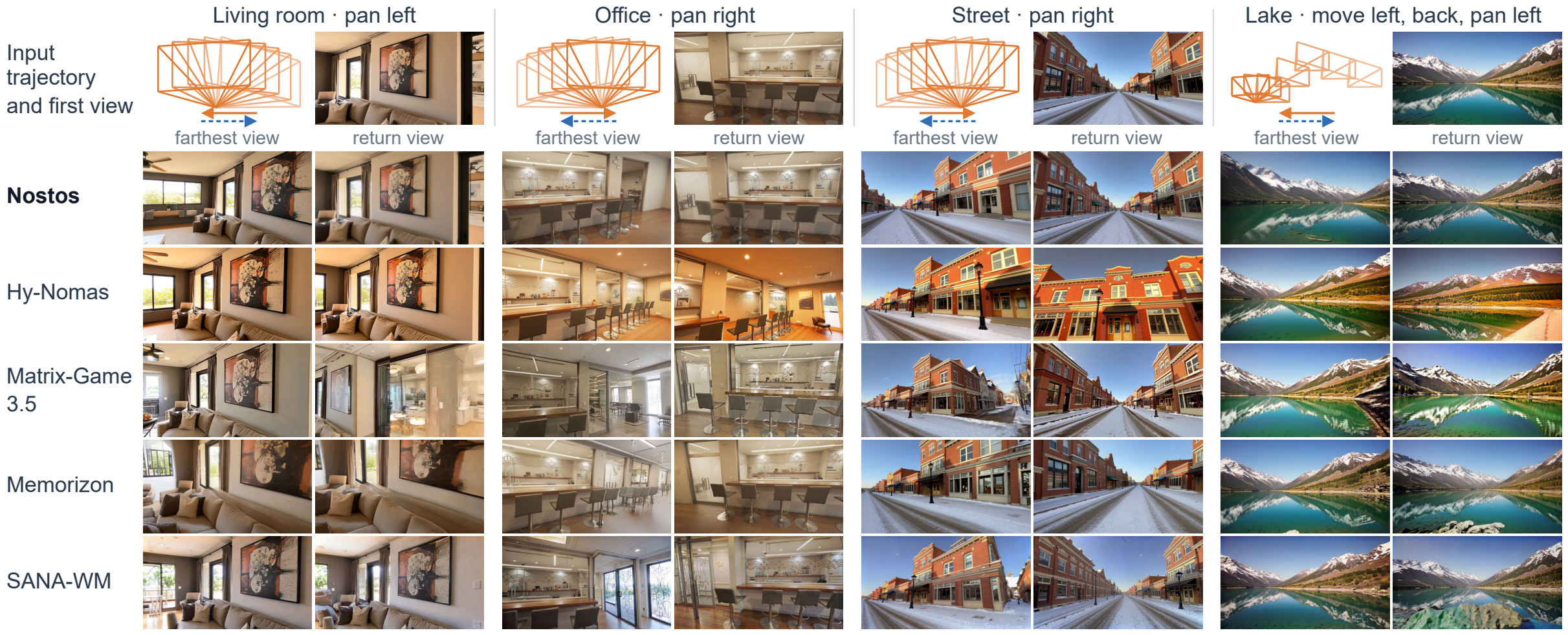}
 \caption{\textbf{First-person held-out comparison against online streaming world models} (288 frames, orange frusta:
 outbound path, dashed blue arrow: retraced return). External baselines condition on the shared initial view, while
 Hy-Nomas and \methodname{} start from text alone. Between turnaround (\texttt{f143}) and return (\texttt{f287}),
 \methodname{} recovers the initial scene across all four worlds; Hy-Nomas drifts to a new scene, Matrix-Game~3.5
 drifts on the living-room and lake paths, Memorizon develops downward pitch drift, and SANA-WM alters interior and
 shoreline geometry.}
 \label{fig:qual_fp_public}
\end{figure*}

\begin{figure*}[!tp]
 \centering
 \input{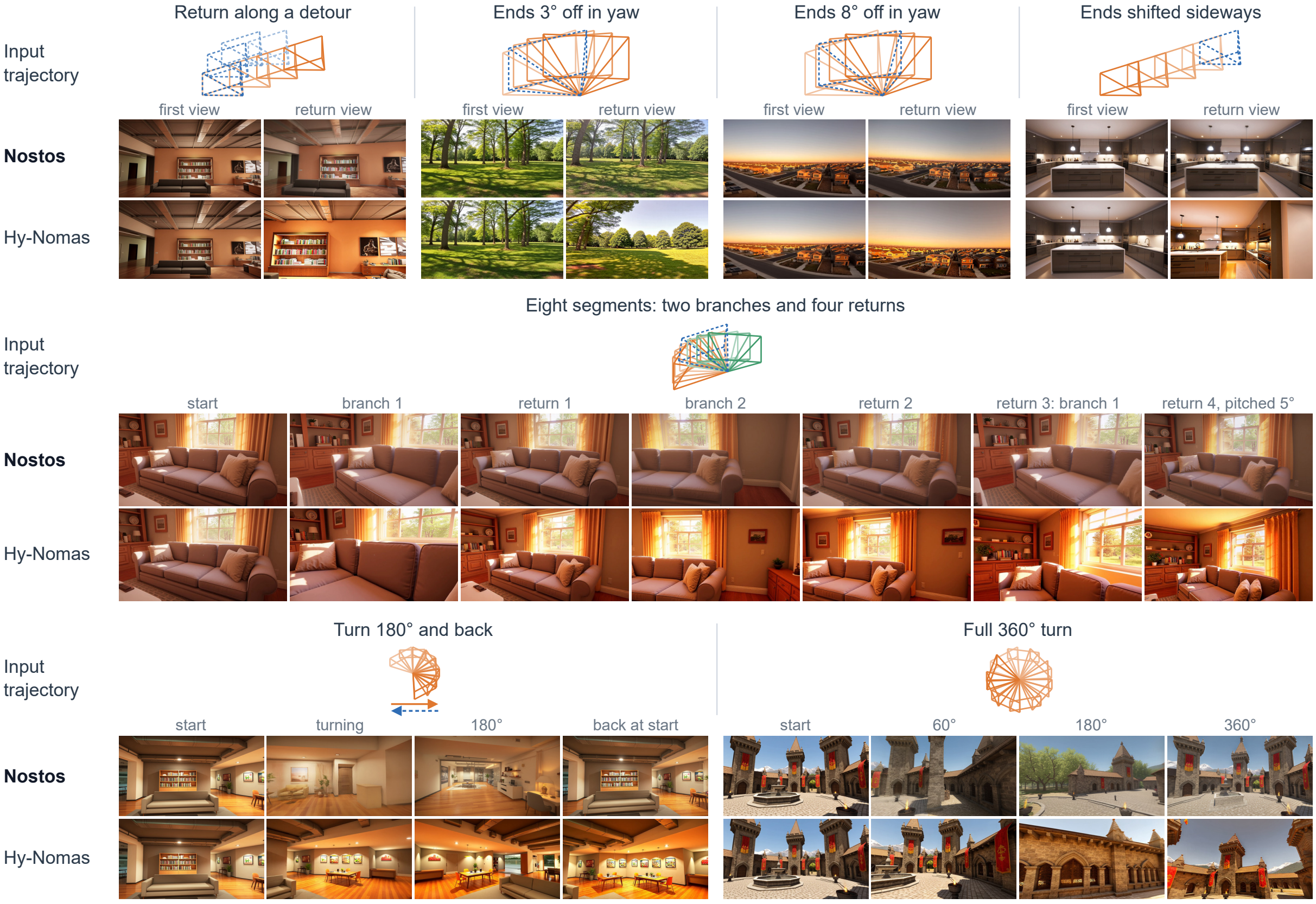}
 \caption{\textbf{First-person revisits on detoured, off-pose, multi-branch, and wide-yaw trajectories} (paired seeds,
 orange frusta: outbound path, dashed blue: non-retraced return, green: second exploration branch). \methodname{}
 restores visible overlap while filling unseen borders, maintains agreement across repeated returns in two-branch
 sessions, and closes $180^\circ$ and $360^\circ$ panoramas.}
 \label{fig:qual_fp_trajectories}
\end{figure*}

Under ego-centric camera control, \methodname{} achieves higher endpoint and route revisit fidelity from text alone than
public online streaming models conditioned directly on the starting image. Without retraining, it also generalizes to
non-mirrored, off-pose, multi-branch, and panoramic trajectories (Table~\ref{tab:heldout},
Figs.~\ref{fig:qual_fp_public} and~\ref{fig:qual_fp_trajectories}).

\begin{table}[!ht]
\centering\footnotesize
\setlength{\tabcolsep}{3pt}
\caption{\textbf{First-person main benchmark on held-out worlds} (288-frame continuous rollouts on one H100 GPU,
App.~\ref{sec:baselines}). Across all 176 paired rollouts, \methodname{} also raises endpoint SSIM over Hy-Nomas from
$0.353$ to $0.461$ under comparable outbound excursion (Turn LPIPS $0.598$ vs.\ $0.650$). \methodname{} runtime is
averaged over all 176 rollouts.}
\label{tab:heldout}
\begin{tabularx}{\textwidth}{@{}l>{\hsize=1.265\hsize\linewidth=\hsize\centering\arraybackslash}X>{\hsize=0.888\hsize\linewidth=\hsize\centering\arraybackslash}X>{\hsize=1.077\hsize\linewidth=\hsize\centering\arraybackslash}X>{\hsize=0.888\hsize\linewidth=\hsize\centering\arraybackslash}X>{\hsize=1.077\hsize\linewidth=\hsize\centering\arraybackslash}X>{\hsize=0.592\hsize\linewidth=\hsize\centering\arraybackslash}X>{\hsize=1.212\hsize\linewidth=\hsize\centering\arraybackslash}X@{}}
\toprule
  & & \multicolumn{2}{c}{Endpoint} & \multicolumn{2}{c}{Route} & \multicolumn{2}{c}{Motion}\\
\cmidrule(lr){3-4}\cmidrule(lr){5-6}\cmidrule(l){7-8}
Method & Time (s)$\downarrow$ & PSNR$\uparrow$ & LPIPS$\downarrow$ & PSNR$\uparrow$ & LPIPS$\downarrow$ & Path & Closer$\uparrow$\\
\midrule
\multicolumn{8}{@{}l}{\emph{Online interactive world models (44 held-out first-person worlds, same frame~0)}}\\
Matrix-Game 3.5 (frame-0 cond.) & 198 & 12.82 & 0.523 & 15.60 & 0.359 & 319 & \textbf{\pz38 / 44\pz}\\
SANA-WM (frame-0 cond.) & \pz53 & 12.47 & 0.620 & 15.29 & 0.449 & 321 & \pz32 / 44\pz\\
Memorizon (frame-0 cond.) & \pz52 & 11.65 & 0.664 & 15.19 & 0.448 & 368 & \pz20 / 44\pz\\
Hy-Nomas (text only) & 235 & \pz9.63 & 0.736 & 11.39 & 0.577 & 313 & \pz\pz6 / 44\pz\\
\oursrow \methodname{} (ours, text only) & 347 & \textbf{14.03} & \textbf{0.505} & \textbf{17.84} & \textbf{0.291} & 182 & \pz30 / 44\pz\\
\midrule
\multicolumn{8}{@{}l}{\emph{Full held-out paired-seed benchmark (44 prompts $\times$ 4 seeds = 176 rollouts)}}\\
Hy-Nomas (text only) & 235 & \pz9.72 & 0.730 & 11.63 & 0.561 & 310 & \pz26 / 176\\
\oursrow \methodname{} (ours, text only) & 347 & \textbf{13.67} & \textbf{0.523} & \textbf{17.45} & \textbf{0.307} & 199 & \textbf{119 / 176}\\
\bottomrule
\end{tabularx}
\end{table}

\paragraph{Held-out benchmark and online streaming baselines.}
Explicit 3D projective memory overcomes the spatial drift of both unaligned lifelong KV caches and frame-0-anchored
streaming models at moderate runtime cost. In Table~\ref{tab:heldout}, native Hy-Nomas finishes closer to the origin
than at the turnaround on only $26/176$ rollouts; \methodname{} raises \emph{Closer} to $119/176$, improves endpoint
PSNR on all $44/44$ prompts ($+3.94\pm 0.28$\,dB paired), and lifts route PSNR from $11.63$ to $17.45$\,dB. On the
44-world public split, Matrix-Game~3.5, SANA-WM, and Memorizon condition directly on frame~0 while \methodname{} starts
from text alone. Even so, \methodname{} achieves the highest endpoint and route fidelity on both PSNR and LPIPS,
beating Matrix-Game~3.5 by $+1.21\pm 0.43$\,dB at the endpoint and $+2.24\pm 0.41$\,dB along the route, and SANA-WM by
$+1.57\pm 0.44$ and $+2.55\pm 0.45$\,dB (Fig.~\ref{fig:qual_fp_public}). Matrix-Game~3.5 and SANA-WM record more
\emph{Closer} rollouts ($38$ and $32$ vs.\ $30/44$) with wider outbound sweeps, while \methodname{} trades a more
conservative outbound path for sharper geometric alignment along the return route at $1.48\times$ native H100 runtime
(Fig.~\ref{fig:stats_analysis}c). Even without an input reference image, camera-space alignment provides stronger
return fidelity than unaligned KV caching or frame-0 anchoring.

\paragraph{Generalization across variable-speed, parallax, branching, and wide-yaw trajectories.}
Because retrieval is indexed by 3D frustum overlap rather than frame timestamps or path symmetry, \methodname{}
transfers directly to asymmetric exploration trajectories, improving return PSNR over Hy-Nomas at every scored revisit
by $+2.91$ to $+5.33$\,dB (Fig.~\ref{fig:qual_fp_trajectories}, App.~Table~\ref{tab:fp_trajectories}). On $2\times$ and
$1.5\times$ faster returns that reach the origin early and hold still, timestamp-agnostic reprojection maintains $15.59$
and $15.51$\,dB during the stay (vs.\ $10.86$ and $10.72$\,dB). On detoured arcs, $3^\circ$--$8^\circ$ yaw offsets, and
lateral parallax shifts with partially unseen borders, \methodname{} restores visible overlap ($13.17$--$13.46$ vs.\
$9.81$--$10.13$\,dB), halves return-entry frame jump ($0.77\times$ vs.\ $1.51\times$), and lets unconditioned low-noise
steps cleanly outpaint uncovered margins under regional color preservation. Over 8-segment two-branch sessions and
$180^\circ$/$360^\circ$ yaw sweeps, repeated origin returns agree closely ($18.10$ vs.\ $10.81$\,dB) while preserving
substantial unseen-branch exploration ($279$ vs.\ $307$\,px), and panoramic closure rises to $15.45$ and $14.44$\,dB
(vs.\ $10.39$ and $9.21$\,dB). Revisit fidelity therefore depends on 3D frustum overlap rather than symmetric timing or
exact pose replay.

\subsection{Ablation Study}
\label{sec:controls}
\begin{figure}[!t]
 \centering
 \includegraphics[width=\textwidth]{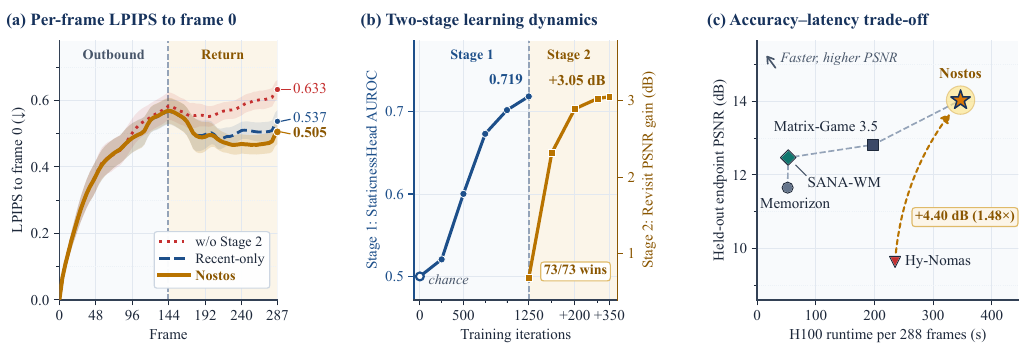}
 \caption{\textbf{Temporal drift trajectories, two-stage learning dynamics, and accuracy--latency trade-off.}
 \textbf{(a)}~Mean $\pm$ SE LPIPS to frame~0 across 24 development rollouts (12 prompts, pose~0 hold over frames~0--47
 and 240--287, turnaround at frame~143). Omitting Stage~2 or \texttt{Slot~1} (\texttt{Recent-only}) leaves substantial
 return drift.
 \textbf{(b)}~Stage-1 \texttt{StaticnessHead} AUROC on 32 unseen episodes and Stage-2 single-step revisit PSNR gain over
 Hy-Nomas across the four active conditioning steps on 73 validation episodes.
 \textbf{(c)}~Held-out endpoint PSNR vs.\ single-H100 runtime per 288 frames on the 44-world benchmark (dashed line:
 Pareto frontier across online streaming models, Table~\ref{tab:heldout}).}
 \label{fig:stats_analysis}
\end{figure}

To verify the specific role of each modeling and training component in Sec.~\ref{sec:method}, we evaluate controlled
ablations across static first-person revisits (24 rollouts), $360^\circ$ yaw loops (5 worlds), and dynamic third-person
game loops (25 trials) in Table~\ref{tab:dev} and Fig.~\ref{fig:stats_analysis}a--b.

\begin{table*}[!tp]
\centering\footnotesize
\setlength{\tabcolsep}{2.2pt}
\caption{\textbf{Ablation study across first-person and third-person benchmarks.}
\textbf{First person:} endpoint PSNR$\uparrow$ / LPIPS$\downarrow$, return-to-outbound sharpness ratio (\emph{Sharp.}),
endpoint PSNR on five $360^\circ$ yaw loops, and outbound pixel \emph{Path} on 24 development rollouts.
\textbf{Third person:} background PSNR$\uparrow$ / LPIPS$\downarrow$, subject DINOv2 similarity, and revisit sharpness
(\emph{Sharp.}) on 25 game-world trials (partial orbit and lap on the 14 custom-designed worlds, seed~0).}
\label{tab:dev}
\begin{tabularx}{\textwidth}{@{}l>{\hsize=1.689\hsize\linewidth=\hsize\centering\arraybackslash}X>{\hsize=0.491\hsize\linewidth=\hsize\centering\arraybackslash}X>{\hsize=0.967\hsize\linewidth=\hsize\centering\arraybackslash}X>{\hsize=0.721\hsize\linewidth=\hsize\centering\arraybackslash}X>{\hsize=1.643\hsize\linewidth=\hsize\centering\arraybackslash}X>{\hsize=0.998\hsize\linewidth=\hsize\centering\arraybackslash}X>{\hsize=0.491\hsize\linewidth=\hsize\centering\arraybackslash}X@{}}
\toprule
 & \multicolumn{4}{c}{First person} & \multicolumn{3}{c}{Third person (25 trials)}\\
\cmidrule(lr){2-5}\cmidrule(l){6-8}
Variant & End PSNR$\uparrow$ / LPIPS$\downarrow$ & Sharp. & $360^\circ$\,PSNR$\uparrow$ & Path (px) & BG PSNR$\uparrow$ / LPIPS$\downarrow$ & Subj.\ DINO$\uparrow$ & Sharp.\\
\midrule
Hy-Nomas & 10.19 / 0.660 & -- & \pz9.21 & -- & 10.60 / 0.624 & 0.797 & 2.17\\
\oursrow \methodname{} (full) & 13.66 / 0.505 & 0.78 & 14.44 & 240 & 15.83 / \textbf{0.391} & \textbf{0.878} & 0.91\\
\midrule
\multicolumn{8}{@{}l}{\emph{(a) Selective memory reader}}\\
\quad w/o \texttt{StaticnessHead} & 13.40 / 0.506 & 0.86 & 14.15 & 247 & 15.59 / 0.397 & 0.862 & 0.98\\
\quad w/o learned \texttt{Null} slot & \textbf{14.39} / \textbf{0.467} & 0.86 & \textbf{14.45} & 233 & \textbf{16.05} / 0.393 & 0.852 & 0.82\\
\midrule
\multicolumn{8}{@{}l}{\emph{(b) Dual-slot memory}}\\
\quad \texttt{Recent-only} (drop \texttt{Slot~1}) & 13.04 / 0.537 & 0.86 & 12.03 & 242 & 14.54 / 0.468 & 0.812 & 0.98\\
\quad \texttt{Long-lag-only} (drop \texttt{Slot~0}) & 13.62 / 0.504 & 0.80 & 13.98 & 248 & 13.88 / 0.465 & 0.858 & 0.90\\
\midrule
\multicolumn{8}{@{}l}{\emph{(c) Image-space projective alignment}}\\
\quad Views pooled to the latent grid & 11.51 / 0.622 & 0.61 & 11.42 & 171 & 13.93 / 0.526 & 0.806 & 0.37\\
\midrule
\multicolumn{8}{@{}l}{\emph{(d) Two-stage solver adaptation}}\\
\quad Stage-1 reader, no Stage 2 & 10.58 / 0.633 & 1.28 & 10.41 & 207 & 11.55 / 0.554 & 0.825 & 2.07\\
\bottomrule
\end{tabularx}
\end{table*}

\paragraph{Selective reader routing.}
Static-persistence estimation and the learnable \texttt{Null} sink are designed to separate static background recall
from live foreground synthesis. In Table~\ref{tab:dev}~(a), removing the \texttt{Null} slot forces attention weights to
sum to one over \texttt{Slot~0} and \texttt{Slot~1}: on purely static first-person scenes where every remembered
surface remains valid, forced memory attention raises pixelwise PSNR ($13.66\to 14.39$\,dB), but in dynamic
third-person worlds it leaks outdated actor features into the live view, lowering subject consistency (\emph{Subj.\
DINO} $0.878\to 0.852$) and revisit sharpness ($0.91\to 0.82$). Keeping \texttt{Null} while dropping
\texttt{StaticnessHead} removes the noise-invariant structural prior at high noise, degrading static ($13.40$\,dB),
panoramic ($14.15$\,dB), and third-person ($15.59$\,dB, \emph{Subj.\ DINO} $0.862$) results alike. Both components are
needed to anchor static geometry without corrupting moving actors.

\paragraph{Complementary dual-slot horizons.}
Splitting retrieval into \texttt{Slot~0} (short horizon) and \texttt{Slot~1} (long lag) tests whether local parallax
and long-range loop closure require separate memory slots. In Table~\ref{tab:dev}~(b), dropping \texttt{Slot~1}
(\texttt{Recent-only}) leaves return LPIPS elevated at $0.537$ vs.\ $0.505$ (Fig.~\ref{fig:stats_analysis}a) and loses
$2.41$\,dB on $360^\circ$ panoramas ($14.44\to 12.03$\,dB) and $1.29$\,dB in third-person background PSNR
($15.83\to 14.54$\,dB). Dropping \texttt{Slot~0} (\texttt{Long-lag-only}) keeps the static first-person endpoint
($13.62$\,dB) where frame~0 directly matches the final pose, yet reduces intermediate route PSNR from $17.27$ to
$14.70$\,dB and loses $1.95$\,dB on third-person orbits and laps ($15.83\to 13.88$\,dB). \texttt{Slot~0} bridges
continuous local parallax, while \texttt{Slot~1} closes wide-angle and multi-pass loops.

\paragraph{Pixel-space projective alignment.}
Pooling retrieved views directly onto the $22\times 40$ latent grid tests whether full-resolution pixel-space warping
and causal re-encoding can be bypassed (Table~\ref{tab:dev}~(c)). Latent-grid pooling hurts every benchmark, lowering
first-person endpoint PSNR by $2.15$\,dB ($13.66\to 11.51$\,dB), $360^\circ$ PSNR by $3.02$\,dB ($14.44\to 11.42$\,dB),
and third-person background PSNR by $1.90$\,dB ($15.83\to 13.93$\,dB) while dropping revisit sharpness to $0.61$ and
$0.37$. Causal video latents are not equivariant to sub-patch 3D warps, so pixel-space projection before re-encoding is
required for sharp registration.

\paragraph{Two-stage continuous-to-discrete adaptation.}
Evaluating the Stage-1 reader directly on the 8-step streaming Euler sampler tests whether continuous-noise pretraining
transfers without discrete-node calibration. Although Stage~1 lifts \texttt{StaticnessHead} validation AUROC from
chance to $0.719$ (Fig.~\ref{fig:stats_analysis}b), zero-shot 8-step evaluation improves over Hy-Nomas by only $+0.39$
to $+1.20$\,dB (Table~\ref{tab:dev}~(d)) and leaves substantial return drift in Fig.~\ref{fig:stats_analysis}a ($0.633$
LPIPS). Brief Stage-2 calibration (350 iterations at the active Euler nodes) raises single-step validation gain from
$+0.68$ to $+3.05$\,dB across all $73/73$ episodes (Fig.~\ref{fig:stats_analysis}b) and yields $+3.08$, $+4.03$, and
$+4.28$\,dB closed-loop gains across first-person, $360^\circ$, and third-person suites (corpus test split in
App.~Table~\ref{tab:test92}). Continuous-noise pretraining learns the structural prior, while discrete-node calibration
adapts reader residuals to large few-step Euler jumps.

\FloatBarrier
\section{Conclusion}
\label{sec:conclusion}
We introduced \kwmethod{\methodname{}}, a view-aligned projective memory for a frozen streaming video DiT. Without
modifying the generator or its lifelong KV cache, \methodname{} projects short-horizon and long-lag past views into the
live camera in pixel space, fuses persistent structure through a static-prior-guided Null-slotted reader, and restricts
conditioning to high-noise layout steps. Across third-person game worlds, ground-truth CARLA loops, image-referenced
scenes, and held-out first-person exploration, this design closes viewpoint loops while keeping foreground actors mobile
and low-noise detail sharp, outperforming public online streaming world models in revisit fidelity, including from text
alone against frame-0-conditioned baselines. Our results show
that spatial drift in streaming video generators stems largely from viewpoint misalignment rather than insufficient
cache capacity, and can be corrected by lightweight camera-space projection aligned with coarse-to-fine denoising.

\clearpage
{\RenewCommandCopy{\emph}{\origemph}\RenewCommandCopy{\textit}{\origtextit}
\bibliography{references}
}

\appendix
\appendixtitle
\section{Implementation Details}
\label{sec:impl}
This appendix documents the index-level equations, module dimensions, causal evidence planes, revisit corpus curation,
two-stage optimization, and online inference pipeline for \methodname{} (Sec.~\ref{sec:method},
Table~\ref{tab:configs}).

\subsection{Formal Mathematical Definitions}
\label{sec:impl_math}

\paragraph{Pure-rotation homography and causal photometric disagreement.}
Under pure camera rotation ($\|o_q-o_{f^*}\|<\epsilon$), past frame $f^*$ warps into live query pose $P_q$ via
planar homography $H=K_{f^*}R_{f^*}^\top R_q K_q^{-1}$. Alongside six geometric and visibility planes, the seventh
evidence plane measures prefix-internal L1 photometric disagreement against a past temporal neighbor $f'$ ($f'=f^*\pm
8$ among generated frames $<48s$):
\begin{equation}
 d_{f^*}(x) = \mathrm{clip}\!\left(
 \frac{\bigl\|I_{f^*}(x) - \mathcal W_{f'\to f^*}(I_{f'})(x)\bigr\|_1}{\tau_{\mathrm{photo}}},\, 0,\, 1\right),
 \label{eq:photo-disagree}
\end{equation}
where $\mathcal W_{f'\to f^*}$ projects $I_{f'}$ into $f^*$ under causal depth $D_{f^*}$ and scale $\alpha^*$ over
mutually visible pixels ($\tau_{\mathrm{photo}}=0.25$).

\paragraph{Auxiliary Block-0 channel-group gate and effective reuse.}
At the DiT input, the pointwise patchifier $(W_{\mathrm{img}},b_{\mathrm{img}})$ maps each noisy latent token
$x_{\sigma,n}$ to $h^{(0)}_n = W_{\mathrm{img}} x_{\sigma,n} + b_{\mathrm{img}}$. Alongside the nine
\texttt{ProjectedSupportCrossAttention} layers (Eq.~\eqref{eq:cross-attn}), the checkpoint includes a zero-initialized
Block-0 residual module (\texttt{EntryBasisMemoryGate}). It attends over $[\texttt{Slot~0}, \texttt{Slot~1},
\texttt{Null}]$ to obtain slot weights $w_{n,k}$ ($m_n=\sum_{k=0}^{1}w_{n,k}$), reuses $(W_{\mathrm{img}},
b_{\mathrm{img}})$ so $b_{\mathrm{img}}$ cancels identically, and applies a group-broadcast product $\odot_G$ with
zero-initialized per-group scale $\eta_{\mathrm{entry}}$ and sigmoid gate $g^{\mathrm{entry}}_n$:
\begin{align}
 h^{\mathrm{mem}}_n &= W_{\mathrm{img}}\!\left(\sum_{k=0}^{1} w_{n,k} z^{\mathrm{cand}}_{n,k}\right) + m_n b_{\mathrm{img}}, \nonumber\\
 \Delta h^{(0)}_n &= a_n\,\Bigl(\tanh(\eta_{\mathrm{entry}})\odot g^{\mathrm{entry}}_n\Bigr)\odot_G\!\left(h^{\mathrm{mem}}_n - m_n h^{(0)}_n\right).
 \label{eq:entry-gate}
\end{align}
Averaging Block~0 (via mean group gate $\bar g^{(0)}_n w_{n,k}$) together with all nine cross-attention layers
($\mathcal L=\{0,\allowbreak 5,\allowbreak 11,\allowbreak\ldots,\allowbreak 53\}$) defines the ten-layer effective slot
reuse probability supervised by $\mathcal L_{\mathrm{stat+reuse}}$:
\begin{equation}
 \bar r_{n,k} = \frac{1}{|\mathcal L|}\sum_{\ell\in\mathcal L} \frac{1}{H_\ell}\sum_{h=1}^{H_\ell}
 g^{(\ell)}_{n,h}\,A^{(\ell)}_{n,h,k}\;\in\;[0,1].
 \label{eq:eff-reuse}
\end{equation}

\paragraph{Region weight renormalization and Stage-1 temporal-difference regularizer.}
In Eq.~\eqref{eq:stage2-loss}, raw partition weights $\omega_r$ are renormalized over non-empty regions via
$\tilde\omega_r$, and Stage~1 adds a low-noise temporal-difference regularizer $\mathcal L_{\mathrm{td}}$ over dynamic
tokens $\Omega_{\mathrm{dyn}}=\Omega_{\mathrm{act}}\cup\Omega_{\mathrm{dis}}$ (with $\Delta_t \hat z_{t,p}=\hat z_{t,p}-
\hat z_{t-1,p}$):
\begin{equation}
 \tilde\omega_r = \frac{\omega_r\,\mathbf{1}[|\Omega_r|>0]}{\sum_{r'\in\{\mathrm{bg},\mathrm{act},\mathrm{dis}\}}\omega_{r'}\,\mathbf{1}[|\Omega_{r'}|>0]},\qquad
 \mathcal L_{\mathrm{td}} = \mathbf{1}[\sigma\le\sigma_{\max}]\,
 \frac{1}{|\Omega_{\mathrm{dyn}}|}\sum_{(t,p)\in\Omega_{\mathrm{dyn}}}
 \left\|\frac{\Delta_t \hat z_{t,p} - \Delta_t z_{t,p}}{\mathrm{RMS}(\Delta_t z)}\right\|_2^2.
 \label{eq:loss-terms}
\end{equation}

\subsection{Projected Memory Reader Architecture and Parameter Budget}
\label{sec:impl_unified}

\texttt{ProjectedMemoryReader} maintains 9,867,033 FP32 trainable parameters ($0.115\%$ of the 8.55B Hy-Nomas DiT):
\begin{itemize}
\item \emph{Shared \textup{\texttt{StaticnessHead}}}: per-slot LayerNorm + MLP \texttt{Linear(39, 64)} + SiLU +
\texttt{Linear(64, 1)} $= \mathbf{2{,}625}$ parameters.
\item \emph{Block-0 \textup{\texttt{EntryBasisMemoryGate}}}: 4-head attention ($d_a=64$) with \texttt{query}
$2049\times 64$ + \texttt{key} $40\times 64$ + \texttt{gate} $2053\times 16 + 16$ (16 channel groups of width 128, zero
bias) + per-head static-prior bias $\beta^{(0)}$ and Null logit $\ell^{\mathrm{null},(0)}$ + zero-initialized group scale
$\eta_{\mathrm{entry}}$ $= \mathbf{166{,}584}$ parameters (Eq.~\eqref{eq:entry-gate}, reusing detached $W_{\mathrm{img}}$).
\item \emph{Nine \textup{\texttt{ProjectedSupportCrossAttention}} layers} ($\ell\in\{5,11,17,23,29,35,41,47,53\}$): per
layer, 4-head attention ($d_a=256$, $d_h=64$) with \texttt{query} $2049\times 256$ + \texttt{key} $40\times 256$ +
unnormalized \texttt{value} $40\times 256$ (omitting LayerNorm) + zero-initialized \texttt{output} $256\times 2048$ +
\texttt{gate} $2053\times 4 + 4$ (conditioned on $[\mathrm{LN}(h^{(\ell)}), \sigma, a, \max c, \max p^{\mathrm{stat}}]$)
+ per-head $\beta^{(\ell)}$ and $\ell^{\mathrm{null},(\ell)}$ $= 1{,}077{,}536$ per layer, totaling
$\mathbf{9{,}697{,}824}$ parameters across 9 layers.
\end{itemize}

\subsection{Seven Causal Evidence Planes and Training Prefix Cache}

\paragraph{Seven bounded causal evidence planes.}
Warping auxiliary geometric maps at $88\times 160$ under the same reprojection transform used for RGB candidates and
pooling onto the $22\times 40$ token grid produces $g^{\mathrm{cand}}\in\R^{N\times 2\times 7}$:
(1)~normalized log temporal age $\log(1+\Delta t)$;
(2)~viewing-ray cosine between source and query sightlines;
(3)~camera baseline-to-depth ratio $\|o_q-o_{f^*}\|/D_{f^*}$;
(4)~depth smoothness confidence $\mathrm{clip}(1-\max(|\nabla_x D|,|\nabla_y D|)/0.15,\,0,1)$;
(5)~log spatial support mass;
(6)~projected token coverage $c_{n,k}$; and
(7)~causal multi-view L1 photometric disagreement $d_{f^*}$ (Eq.~\eqref{eq:photo-disagree}).

\paragraph{Offline training prefix caches.}
Offline training prefix caches use the online projection and 7-plane pipeline (App.~\ref{sec:impl_inference}), enforcing
a $\ge 4$\,s ($96$-frame) lag for \texttt{Slot~1} and using Qwen2.5-VL-7B \citep{qwen25vl} text embeddings.

\subsection{Native-HD Revisit Corpus and Two-Stage Optimization}

\paragraph{Three-family native-HD revisit dataset.}
We curate a native-HD ($\ge 1280\times 720$ and $4096\times 2048$ equirectangular) 3D-consistent revisit corpus of
6--8-segment episodes free of upscaled or composited clips. Scene-disjoint splits yield 73 validation episodes and 85
closed-loop held-out revisit test episodes (Tables~\ref{tab:tp_worlds} and~\ref{tab:test92}):
\begin{itemize}
\item \emph{CARLA~0.9.16 \citep{carla} third-person loops}: urban drives, rides, and walks following a vehicle, cyclist, motorcyclist,
or pedestrian, rendered natively at $1280\times 720$ and center-cropped to $1280\times 704$ across disjoint towns
(\texttt{Town02} validation: 41 episodes, \texttt{Town07} held-out revisit test: 43 loops, excluding 3 straight
non-returning routes and 4 pedestrian runs ending in a vehicle-collision camera instability). Supervision marks the
ego-subject, all pedestrians, and any actor with peak speed $\ge 0.25$\,m/s, angular speed $\ge 5^\circ$/s, or episode
displacement $>0.30$\,m as dynamic. Sky pixels ($z\ge 350$\,m) are excluded from $\Omega_{\mathrm{act}}$, and CARLA's
aggregate sampling weight is capped at $\le 30\%$.
\item \emph{WorldRover \citep{worldrover} UE5 spherical panoramas}: dual-calibrated equirectangular scenes (paired $f_0$ calibration error
$\le 1.5\%$, within-panorama consistency $\le 2.5\%$) providing wide $180^\circ$--$360^\circ$ rotational loop closures
(held-out test: 20 episodes).
\item \emph{First-person walking trajectories}: WorldRover-FP \citep{worldrover} and epipolar-verified 1080p Sekai-Game \citep{sekai} walking clips
($0.491$\,px median epipolar error, $194/200$ cheirality pass rate, held-out test: 22 Sekai episodes).
\end{itemize}

\paragraph{Objective and two-stage training schedule.}
Equation~\eqref{eq:stage2-loss} sets $\lambda_{\mathrm{sr}}=0.10$, augmented in Stage~1 with $\lambda_{\mathrm{td}}=0.05$
($\sigma_{\max}=0.60$, Eq.~\eqref{eq:loss-terms}). Online augmentations apply $20\%$ single-slot dropout and $15\%$
cross-episode \texttt{Slot~1} distractors. Both stages use global batch size~32, AdamW \citep{adamw} (weight decay $0.01$, gradient
norm clip $1.0$), and causal lifelong KV writes of up to $(S-1)\times 11{,}840$ tokens ($\sigma_c=0.05$ across segments
preceding the final backpropagated segment). Each step backpropagates through up to 3 revisit-focused segments per
episode (sampled from segments 2--7, concentrated on segment~5 during the first 250 Stage-1 iterations):
\begin{itemize}
\item \emph{Stage~1 (Base-AR backbone)}: 1,250 iterations with 150-iteration linear warmup to $10^{-4}$ (held until
iteration 250), constant learning rate $1.4\times 10^{-4}$ thereafter, online FP32 EMA ($\text{half-life}=250$), and
70\% Logit-Normal ($\mathrm{sigmoid}(0.8\,\xi)$) / 30\% Uniform $[0.02,0.98]$ noise sampling.
\item \emph{Stage~2 (8-step Euler inference backbone, $\text{shift}=5.0$)}: initialized from the Stage-1 EMA weights and
calibrated for 350 iterations with 30-iteration linear warmup to $5\times 10^{-5}$, cosine decay to $5\times 10^{-6}$,
online FP32 EMA ($\text{half-life}=75$), and uniform sampling over the four active Euler read noise levels
(App.~\ref{sec:impl_inference}) using recomputed 8-step camera embeddings.
\end{itemize}

\subsection{Inference}
\label{sec:impl_inference}

During online autoregressive rollout ($704\times 1280$), \methodname{} executes each segment through the three runtime
stages below.

\paragraph{Online causal prefix bank and full-resolution candidate preparation.}
As each generated segment $<s$ finishes denoising, keyframes at temporal stride~4 are decoded and stored in $\mem_{<s}$
alongside monocular metric depth predicted once per keyframe by Depth Anything~3 \citep{depthanything3} (DA3-Nested at resolution 504). A
per-world translation scale $\alpha^*$ is calibrated on past outward frames $<48s$ via masked L1 photometric error.
Given live query poses $P_s$, frustum overlap against cached keyframes is scored on a $16\times 28$ ray grid (discarding
back-facing views with forward sightline cosine $<-0.25$) to select \texttt{Slot~0} (preceding segment, $<4$\,s recent)
and \texttt{Slot~1} (prior segments $<s-1$ at $\ge 2$\,s / $48$-frame lag). Matched keyframes are warped into each query
frame $q$ at $704\times 1280$ via planar homography when $\|o_q-o_{f^*}\|<\epsilon$ or Z-buffered RGB-D forward
splatting under translation ($|\Delta D|/D>0.08$ depth-discontinuity filter, $2\times 2$ splat kernel). Uncovered pixels
($M_{q,k}=0$) are padded via normalized spatial diffusion for autoencoder boundary stability, and leading uncovered
frames are filled from the earliest valid warped frame. The 48-frame clip is then tail-padded to an 80-frame ($2\times
40$) tile, encoded in query order by \texttt{DC-AE-V} \citep{dcvideogen}, and sliced to the first 12 latent frames. Pooling visibility onto
$12\times 22\times 40$ sets token coverage $c_{n,k}$ and binary slot availability $a_{n,k}=\mathbf{1}[c_{n,k}\ge 0.25]$,
with unavailable slots zeroed.

\paragraph{Empty-memory bypass and KV-cache write.}
Whenever $\sum_n a_n=0$ (as on $S_0$ and unvisited exploration branches), candidate preparation, reader conditioning
across blocks $\mathcal L$ (App.~\ref{sec:impl_math}), and low-frequency latent preservation are skipped so execution matches native
Hy-Nomas. After segment $s$ finishes denoising, clean latent $z_s$ is appended to $\kv_{<s+1}$ with reader layers
disabled (Sec.~\ref{sec:unified_reader}).

\paragraph{High-noise conditioning schedule and $8\times 8$ low-frequency latent preservation.}
The 8-step Euler inference sampler ($\text{shift}=5.0$) steps through noise levels $1.0$, $0.972$, $0.938$, $0.893$,
$0.833$, $0.750$, $0.625$, and $0.417$. Reader layers are active during the first four high-noise steps ($\sigma\ge
0.85$, ending at handoff node $\sigma_r=0.893$). Over the final four steps, all reader layers are bypassed and
low-frequency latent preservation (Eq.~\eqref{eq:tone-hold}) is applied. Specifically, $B(\cdot)$ computes per-frame,
per-channel $8\times 8$ block means of the clean latent estimate $\hat z_\sigma$ across all tokens on the $22\times 40$
grid (including newly disoccluded borders) and bilinearly interpolates them back to $22\times 40$. Replacing
$B(\hat z_\sigma)$ with the handoff block means $B(\hat z_{\sigma_r})$ preserves regional color and exposure before
advancing the Euler step via Eq.~\eqref{eq:streaming-dit}.

\paragraph{Runtime and memory footprint.}
Across six-segment (288-frame) online rollouts on one NVIDIA H100 GPU, peak allocated memory is $74.4$\,GB (vs.\
$57.0$\,GB for native Hy-Nomas) and mean wall-clock runtime is $347$\,s (vs.\ $235$\,s natively). Each memory-active
$2$\,s segment averages $30.4$\,s (vs.\ $10.8$\,s natively), of which $13.0$\,s are spent on candidate decoding, depth
prediction, 3D splatting, and causal re-encoding.

\begin{table}[ht]
\centering\footnotesize
\setlength{\tabcolsep}{5pt}
\caption{\textbf{Architecture, training, and inference configuration of \methodname{}.}}
\label{tab:configs}
\begin{tabularx}{\textwidth}{@{}l>{\raggedright\arraybackslash}X@{}}
\toprule
Component & Configuration\\
\midrule
Base backbones & Hy-Nomas 8.55B DiT (54 blocks, $d_{\mathrm{model}}=2048$, $C=32$): Base-AR \& 8-step Euler ($\text{shift}=5.0$)\\
Learnable memory reader & 9,867,033 FP32 params (0.115\% of DiT): \texttt{StaticnessHead} (2.6K) + EntryGate (167K) + 9$\times$CrossAttn (9.70M)\\
Training objective & Region flow ($0.50/0.25/0.25$) + $0.10$ balanced static/reuse BCE (+ $0.05$ Stage-1 $\mathcal L_{\mathrm{td}}$ for $\sigma\le 0.60$)\\
Augmentations & Online 20\% single-slot dropout + 15\% cross-episode distractor ($y^{\mathrm{reuse}}=0$)\\
Stage-1 Base-AR training & 1,250 iterations (batch 32), peak LR $1.4\times 10^{-4}$, EMA half-life 250, 70/30 $\sigma$ mix\\
Stage-2 calibration & 350 iterations (batch 32), cosine LR $5\times 10^{-5}\to 5\times 10^{-6}$, EMA half-life 75, 4 active read nodes\\
Inference schedule & Reader active on first 4 of 8 Euler steps ($\sigma\ge 0.85$); $8\times 8$ block-mean preservation on last 4\\
\bottomrule
\end{tabularx}
\end{table}
\FloatBarrier

\needspace{5\baselineskip}
\section{Experimental Setup and Benchmark Protocols}
\label{sec:exp_setup}

\subsection{Benchmark Trajectories and Evaluation Metrics}

\paragraph{Prompts and trajectory protocols.}
First-person WorldScore \citep{worldscore} splits (Sec.~\ref{sec:setup}) span pure yaw rotations, lateral translations,
forward/backward translation, and composite paths. Wide $180^\circ$ and $360^\circ$ yaw loops add four and five further
worlds (App.~\ref{sec:fp_paths}), and third-person suites are detailed in App.~\ref{sec:tp_game_suite}. Under the
standard six-segment protocol, each rollout generates 288 continuous frames ($24$\,fps, 48 frames per segment):
segment~0 holds at initial pose~$P_0$, segments~1--2 move outward, segments~3--4 retrace the commanded poses back to
$P_0$, and segment~5 holds at $P_0$ (eight-segment branching protocol in App.~\ref{sec:fp_paths}).

\paragraph{Metrics and statistical aggregation.}
First-person rollouts report:
\begin{itemize}
\item \emph{Endpoint fidelity}: PSNR$\uparrow$, SSIM$\uparrow$ \citep{ssim}, and LPIPS-AlexNet$\downarrow$ \citep{lpips}
comparing frame~287 against frame~0 (or against homography-warped frame~0 over the mutually visible region on off-pose
returns).
\item \emph{Route fidelity}: mean PSNR and LPIPS across the 24 pose-matched outbound/return frame pairs
$(143-k,\,144+k)$ for $k\in\{0,4,\ldots,92\}$.
\item \emph{Action controllability}: \emph{Path} (cumulative outbound pixel displacement estimated via
quarter-resolution Hann-windowed phase correlation \citep{reddy1996fft} over 4-frame intervals), alongside \emph{Turn}
(frames~0 vs.~143) and \emph{Closer} (Sec.~\ref{sec:setup}).
\end{itemize}
For paired first-person comparisons, trial metrics are averaged within each prompt before computing paired mean
differences ($\pm$ standard error across prompts) and prompt-level win counts. In third-person suites, pairing is
computed per trial. Because GPU depth splatting uses atomic rasterization, two independent runs of \methodname{} across
the 84 game-world trials differ by $+0.07\pm 0.06$\,dB in background PSNR and $-0.001\pm 0.003$ in background LPIPS
(mean absolute per-trial difference $0.33$\,dB).

\subsection{Online Baselines and Evaluation Protocol}
\label{sec:baselines}

Hy-Nomas \citep{hynomasreport,hynomas2026}, Matrix-Game~3.5 \citep{matrixgame35}, Memorizon \citep{memorizon}, and
streaming SANA-WM \citep{sanawm} (chunk-wise KV-cached hybrid linear DiT) use their official released checkpoints:
\begin{itemize}
\item \emph{First-person 44-world suite (Table~\ref{tab:heldout})}: External models start from the shared frame~0 of
Hy-Nomas and \methodname{} and follow a 288-frame VGGT \citep{vggt} camera trajectory estimated on outbound frames and
mirrored on return.
\item \emph{Third-person game suite (Table~\ref{tab:tp_game})}: Frame~0 is bit-identical between Hy-Nomas and
\methodname{} (App.~\ref{sec:impl_inference}). External models condition on frame~0 with combined scene and subject
prompts along the exact pixel-frame trajectory, scaled to meters via DA3-Nested \citep{depthanything3} subject depth $z_{\mathrm{subj}}$ on
frame~0 ($s=\mathrm{clip}(z_{\mathrm{subj}},1.5,12.0)/2.5$\,m/unit). Memorizon uses its third-person training tag
(\emph{Third-person perspective}, \emph{character visible}), whereas Matrix-Game~3.5's public checkpoint
(\texttt{first-person.safetensors}) is ego-centric ($60$, $65$, and $221$\,s/trial on one H100 for SANA-WM, Memorizon,
and Matrix-Game~3.5).
\item \emph{CARLA \textup{\texttt{Town07}} suite (Table~\ref{tab:tp_worlds})}: Hy-Nomas and \methodname{} continue from
segment~0, while external models condition on rendered frame~0 under exact simulator OpenCV extrinsics $P_0^{-1}P_f$ and
intrinsics $K$ ($57$, $60$, and $210$\,s/episode).
\end{itemize}

\subsection{Third-Person Suites}
\label{sec:tp_game_suite}

\paragraph{Image-referenced third-person protocol.}
For qualitative single-image-initialized rollouts (Sec.~\ref{sec:image_ref}, Fig.~\ref{fig:qual_img_ref}), each
reference image is aspect-cropped to $1280\times 704$ and encoded into 12 latents clamping a stationary 48-frame
($2.0$\,s) hold segment~0, populating $\kv_{<1}$ and prefix bank $\mem_{<1}$ before camera motion begins. Segments~1--7
then execute a 336-frame ($14.0$\,s) round-trip excursion ($110^\circ$ orbits, $180^\circ$ front-facing orbits, or
$110^\circ$ look-away turns), while external streaming models condition on the shared frame~0 along the same metric
trajectory.

\paragraph{Worlds of the game-world revisit suite.}
Of the 21 text-started worlds, 14 scenes place distinct landmarks to the left, right, and front of the subject: a knight
in a market square, a courier at a rainy night crossing, an astronaut at an outpost, a hatchback at a lakeside
roundabout, a rider in an arena, a motorboat in a harbor, a hiker in a snowy village, a red panda on a low-poly island,
a surveyor among desert ruins, a race car on an oval track, a coupe on a city avenue, a technician in a cargo bay, an
apprentice in a museum hall, and a visitor at a night fairground. The remaining seven worlds are third-person entries
from \texttt{Hy-Nomas-Bench} (B2-0005, 0031, 0032, 0035, 0079, 0085, and 0088), unmodified apart from a single opening
clause specifying the subject's initial state. After segment~0, text prompts contain no landmark descriptions, ensuring
that departed places can return only through memory.

\paragraph{Camera paths.}
Four loops are specified as per-frame extrinsics under standard keyboard bindings (\texttt{W}/\texttt{A}/\texttt{S}/\texttt{D}
for translation and arrow keys for rotation).
(1)~\emph{Orbit and back} (6 segments, 288 frames, $20^\circ$/s) orbits $110^\circ$ via \texttt{A}+$\rightarrow$ and
returns via \texttt{D}+$\leftarrow$.
(2)~\emph{Look away and back} (6 segments, 288 frames, $20^\circ$/s) executes a $110^\circ$ in-place yaw rotation away
and back.
(3)~\emph{Lap} (8 segments, 384 frames, $30^\circ$/s) drives a circular forward loop via \texttt{W}+$\leftarrow$ and
continues across the initial third on a second pass.
(4)~\emph{Full orbit} (8 segments, 384 frames, $30^\circ$/s) completes a $360^\circ$ orbit and continues across the
initial third on a second pass. Vehicles run driving laps and parked orbits, and running six worlds with a second seed
yields the trial counts in Table~\ref{tab:tp_game}.

\paragraph{Third-person metrics.}
Each trial defines eight evenly spaced pose-matched frame pairs $(f_{\mathrm{early}}, f_{\mathrm{late}})$ across the
revisit segment:
\begin{itemize}
\item \emph{Background fidelity (\textup{BG} PSNR / LPIPS)}: scored between $f_{\mathrm{late}}$ and $f_{\mathrm{early}}$
outside the union of both frames' foreground subject masks (extracted via SegFormer-B2 \citep{segformer} and DINOv2 \citep{dinov2}).
\item \emph{Subject consistency (\textup{Subj.\ DINO})}: DINOv2 \citep{dinov2} cosine similarity between padded subject
crops. When one frame lacks a mask, a central crop ($35\%$--$95\%$ height, $30\%$--$70\%$ width) is used; pairs where
neither frame contains the subject ($29$ for \methodname{}, $10$ for Hy-Nomas, $187$ for Matrix-Game~3.5, $222$ for
Memorizon, and $16$ for SANA-WM across $672$ pairs) are excluded.
\item \emph{Subject motion (\textup{Subj.\ mot.})} and \emph{sharpness (\textup{Sharp.})}: mean absolute pixel
difference between $f_{\mathrm{late}}$ and $f_{\mathrm{late}-4}$ inside the revisit subject mask (omitted when
$f_{\mathrm{late}}$ lacks a mask: $75$, $34$, $316$, $284$, and $50$ of $672$ pairs for \methodname{}, Hy-Nomas,
Matrix-Game~3.5, Memorizon, and SANA-WM), and the $f_{\mathrm{late}}$-to-$f_{\mathrm{early}}$ luma Laplacian-variance
ratio.
\end{itemize}

\paragraph{CARLA \texttt{Town07} ground-truth protocol.}
Across the 43 held-out revisit episodes (Table~\ref{tab:tp_worlds}), the 22 vehicle loops cover $1.3$ laps (repeating
initial poses over the final $2$--$2.5$\,s) and the 21 pedestrian/cyclist loops cover $\sim 0.97$ laps finishing within
$1.3$--$2.2$\,m of the origin (within $1$\,m on four bicycle runs), with the followed subject as the sole moving actor
in 42 of 43 episodes. Rollouts retain the first rendered 48-frame segment ($2.0$\,s at $24$\,fps, or $1.5$\,s at
$32$\,fps) as initial context, generate subsequent segments causally up to the segment with peak long-lag
overlap, and score three evenly spaced frames of that revisit segment.

\subsection{Further First-Person Trajectory Suites}
\label{sec:fp_paths}
Across all four non-mirrored trajectory families in Table~\ref{tab:fp_trajectories}, \methodname{} restores overlapping
structure and smooths return entry without symmetric timing (Fig.~\ref{fig:qual_fp_trajectories}). On $2\times$ and
$1.5\times$ faster returns (reaching $P_0$ at frames~191 and~207 and holding thereafter), return PSNR rises from
$12.49\to 17.74$ and $12.23\to 17.39$\,dB and holds steady at $15.59$ and $15.51$\,dB (vs.\ $10.86$ and $10.72$\,dB),
reflecting pose- rather than frame-indexed retrieval. On detoured arcs and off-pose returns ($3^\circ$ or $8^\circ$ off
in yaw, or shifted laterally by $6\%$ of reach), \methodname{} lifts overlap PSNR by $+3.04$ to $+3.63$\,dB and halves
transition jump ($J_{240}$ $1.51\times\to 0.77\times$). Across two-branch sessions (R1--R4) and
$180^\circ$/$360^\circ$ sweeps, R1$\leftrightarrow$R2 agreement rises by $+7.29$\,dB and wide panoramas close smoothly
across asymmetric timing, parallax, and multi-visit paths.

\begin{table*}[ht]
\centering\footnotesize
\setlength{\tabcolsep}{3pt}
\caption{\textbf{First-person generalization across non-mirrored trajectory families} (online start-frame coordinates).
PSNR$\uparrow$ / LPIPS$\downarrow$ are computed over visible overlap with the reference view. \emph{Stay} and
\emph{Hold} denote mean PSNR across frames held at the return pose. $J_{240}$ and \emph{Max frame jump} measure
frame-to-frame difference at frame~240 and peak difference during return/hold, normalized by the median outbound step
difference. \emph{Sweep} is cumulative pixel displacement during rotation, and \emph{Jump} normalizes arrival step
difference by the median rotational step difference.}
\label{tab:fp_trajectories}
\begin{tabularx}{\textwidth}{@{}llcc>{\raggedright\arraybackslash}X@{}}
\toprule
Trajectory Family & Protocol & Hy-Nomas & \methodname{} (ours) & Regime Metric (Hy-Nomas / Ours)\\
\midrule
\multirow{2}{*}{\emph{Variable speed}} & $2\times$ faster return (12 worlds, end \texttt{f287}) & 10.07 / 0.691 & \textbf{14.33 / 0.486} & Stay PSNR: 10.86 / \textbf{15.59}\\
 & $1.5\times$ faster return (12 worlds, end \texttt{f287}) & 10.31 / 0.672 & \textbf{14.26 / 0.480} & Stay PSNR: 10.72 / \textbf{15.51}\\
\midrule
\multirow{4}{*}{\emph{Detoured / off-pose}} & Detoured arc, rejoins pose~0 (12 worlds) & 10.13 / 0.671 & \textbf{13.17 / 0.530} & Boundary jump $J_{240}$: $1.51\times$ / {\boldmath\bfseries $0.77\times$}\\
 & Ends $3^\circ$ off in yaw (12 worlds) & \pz9.87 / 0.686 & \textbf{13.46 / 0.526} & Hold PSNR: 10.03 / \textbf{13.78}\\
 & Ends $8^\circ$ off in yaw (12 worlds) & \pz9.81 / 0.691 & \textbf{13.44 / 0.539} & Unseen border $\approx 12\%$ (Hold: \textbf{13.74})\\
 & Ends shifted sideways (10 worlds, parallax) & 10.12 / 0.677 & \textbf{13.38 / 0.521} & Max frame jump: $2.55\times$ / {\boldmath\bfseries $2.30\times$}\\
\midrule
\multirow{4}{*}{\emph{Multi-turn (8 seg)}} & R1 return to $P_0$ (\texttt{f143}, 12 worlds) & 11.66 / 0.558 & \textbf{14.57 / 0.420} & Branch~2 unseen path: 307 / 279\,px\\
 & R2 second return to $P_0$ (\texttt{f239}) & 10.83 / 0.618 & \textbf{15.48 / 0.419} & R1$\leftrightarrow$R2 agreement: 10.81 / \textbf{18.10\,dB}\\
 & R3 non-origin revisit Branch~1 (\texttt{f287}) & \pz9.60 / 0.677 & \textbf{14.93 / 0.465} & Non-origin gain: {\boldmath\bfseries $+5.33$\,dB}\\
 & R4 late off-pose $P_0{+}5^\circ$ pitch (\texttt{f383}) & 10.50 / 0.679 & \textbf{14.64 / 0.475} & 90.0\% visible overlap ({\boldmath\bfseries $+4.14$\,dB})\\
\midrule
\multirow{2}{*}{\emph{Wide yaw loops}} & $180^\circ$ yaw sweep and return (4 worlds, 288 fr) & 10.39 / 0.705 & \textbf{15.45 / 0.354} & Sweep/Jump: 2,525, $0.71\times$ / {\boldmath\bfseries 3,986\,px, $0.40\times$}\\
 & $360^\circ$ full-circle (5 game worlds, 384 fr) & \pz9.21 / 0.746 & \textbf{14.44 / 0.449} & Sweep/Jump: 3,180, $1.47\times$ / {\boldmath\bfseries 3,883\,px, $0.92\times$}\\
\bottomrule
\end{tabularx}
\end{table*}

\subsection{Held-Out Training Corpus Revisit Split}
Across all 85 held-out revisit episodes of the training corpus (App.~\ref{sec:impl}), \methodname{} beats Hy-Nomas in
every episode ($85/85$ on PSNR and LPIPS) while preserving visual sharpness (Table~\ref{tab:test92}). Each rollout
starts from the episode's first rendered segment and scores all generated segments with $\ge 20\%$ long-lag ($>4$\,s)
coverage across the whole frame. Unlike Table~\ref{tab:tp_worlds}, which scores three peak-revisit frames outside actor
masks, this whole-frame protocol includes foreground actors (accounting for $13.76$ vs.\ $14.85$\,dB on CARLA laps).
Even under whole-frame scoring, \methodname{} lifts paired PSNR by $+4.58\pm 0.15$\,dB ($9.44\to 14.02$\,dB) and lowers
LPIPS by $-0.141\pm 0.006$, with $+3.85$ to $+5.37$\,dB gains across CARLA \citep{carla}, WorldRover \citep{worldrover}, and Sekai \citep{sekai} at $0.87$ sharpness
relative to \texttt{DC-AE-V} \citep{dcvideogen} reconstructed ground truth.

\begin{table}[ht]
\centering\footnotesize
\setlength{\tabcolsep}{3pt}
\caption{\textbf{Closed-loop autoregressive rollouts on the 85 held-out revisit episodes of the training corpus.}
Entries report whole-frame PSNR$\uparrow$ / LPIPS$\downarrow$ against ground truth / sharpness ratio relative to
\texttt{DC-AE-V}-reconstructed ground truth.}
\label{tab:test92}
\begin{tabularx}{\textwidth}{@{}l>{\hsize=0.491\hsize\linewidth=\hsize\centering\arraybackslash}X>{\hsize=1.255\hsize\linewidth=\hsize\centering\arraybackslash}X>{\hsize=1.254\hsize\linewidth=\hsize\centering\arraybackslash}X@{}}
\toprule
Dataset family (revisit regime) & Episodes & Hy-Nomas & \methodname{} (ours)\\
\midrule
CARLA laps (second pass) & 22 & \pz8.39 / 0.739 / 2.60 & \textbf{13.76} / \textbf{0.573} / 0.75\\
CARLA loops ending near start & 21 & \pz9.42 / 0.718 / 3.43 & \textbf{13.96} / \textbf{0.575} / 0.90\\
WorldRover (rotational return during translation) & 20 & \pz9.43 / 0.738 / 2.69 & \textbf{13.28} / \textbf{0.617} / 0.84\\
Sekai walks (long-range forward overlap) & 22 & 10.54 / 0.705 / 2.95 & \textbf{15.01} / \textbf{0.570} / 1.00\\
\midrule
All revisit episodes & 85 & \pz9.44 / 0.725 / 2.92 & \textbf{14.02} / \textbf{0.583} / 0.87\\
\bottomrule
\end{tabularx}
\end{table}
\FloatBarrier

\needspace{5\baselineskip}
\section{Limitations}
\label{sec:limitations}

\begin{itemize}\setlength{\itemsep}{2pt}
\item \emph{Monocular depth under translation and long-lag loops.} During translational camera motion, \methodname{}
warps cached keyframes using single-view monocular depth predictions and a single causal scale factor $\alpha^*$. Thin
structures such as foliage, railings, and poles can retain parallax residuals in warped \texttt{Slot~1} candidates, and
long unidirectional circuits exhibit lower revisit sharpness than shorter-lag turns (Table~\ref{tab:tp_game}).
\item \emph{Conservative outbound displacement.} Driven by identical camera commands, \methodname{} traverses a shorter
outbound pixel path than native Hy-Nomas ($199$ vs.\ $310$\,px, Sec.~\ref{sec:first_person}), reflecting tighter
geometric anchoring from \texttt{Slot~0} during exploration.
\item \emph{Foreground subject persistence.} Memory conditioning dampens foreground motion and occasionally loses the
tracked subject on long third-person excursions (Sec.~\ref{sec:third_person}). Because \texttt{StaticnessHead} relies on
projected appearance and short-term causal cues, an actor standing nearly still in past frames can be misclassified as
static background.
\item \emph{Inference latency and memory.} Full 288-frame rollouts require $1.48\times$ the wall-clock time ($347$\,s
vs.\ $235$\,s) and $+17.4$\,GB peak GPU memory on one H100 due to candidate preparation and re-encoding
(App.~\ref{sec:impl_inference}). Neither system yet runs at interactive frame rates on a single GPU.
\item \emph{Intentional world state edits.} Because static geometry is treated as invariant across visits, deliberate
player-triggered changes to the environment (such as opening a door or moving an object) or gradual lighting and weather
shifts between visits are not yet updated in memory \citep{liveworld,statefulvwm}.
\item \emph{Evaluation scope.} Experiments use a single streaming backbone (Hy-Nomas, 8.55B) over horizons up to 8
segments (384 frames) driven by scripted command trajectories rather than live human play.
\end{itemize}

\end{document}